\documentclass[10pt,twocolumn,letterpaper]{article}

\usepackage[pagenumbers]{cvpr} %

\usepackage{xr-hyper}

\definecolor{cvprblue}{rgb}{0.21,0.49,0.74}
\usepackage[pagebackref,breaklinks,colorlinks,allcolors=cvprblue]{hyperref}

\def\confName{CVPR}
\def\confYear{2027}

\usepackage{microtype} %
\usepackage{xcolor}
\definecolor{modelcolor}{RGB}{70,60,200}

\usepackage{amsmath, amssymb}
\usepackage[ruled,vlined]{algorithm2e}
\usepackage{bm}
\usepackage[most]{tcolorbox}
\usepackage{booktabs}
\usepackage{multirow}
\usepackage{subcaption}
\usepackage{caption}
\usepackage{tikz}
\usepackage{enumitem}
\usepackage{changepage}
\usepackage{wrapfig}
\usepackage{titletoc}
\usepackage{hyperref}
\usepackage{placeins}
\usepackage{graphicx}
\usepackage{booktabs}
\usepackage{multirow}
\usepackage{adjustbox}
\usepackage{float}
\usepackage{graphicx}
\usepackage{subcaption}

\usepackage{colortbl}
\usepackage{makecell}

\definecolor{palGreen}{HTML}{A9D18E}    %
\definecolor{palGreenDk}{HTML}{5B9A36}  %
\definecolor{palBlue}{HTML}{6FC0FB}     %
\definecolor{palBlueDk}{HTML}{3C91E6}   %
\definecolor{palOrange}{HTML}{FFB15A}   %
\definecolor{palPurple}{HTML}{866CB2}   %
\definecolor{palGray}{HTML}{97999E}     %
\definecolor{palYellow}{HTML}{FDF4B3}   %
\definecolor{palUp}{HTML}{1A7F37}       %
\definecolor{palDown}{HTML}{C2410C}     %

\definecolor{figBlue}{HTML}{2A78D6}     %
\definecolor{figWarm}{HTML}{D3D2CC}     %
\definecolor{figWarmDk}{HTML}{9D9A93}   %
\definecolor{figGrid}{HTML}{EBEAE5}     %
\definecolor{figInk}{HTML}{1D1D1B}      %
\definecolor{figNote}{HTML}{6B6A66}     %

\colorlet{oursbg}{figBlue!10!white}     %
\colorlet{groupbg}{figGrid!70!white}    %
\colorlet{bgtint}{figBlue!12!white}     %
\colorlet{tgtint}{figWarm!55!white}     %
\colorlet{notegray}{figNote}            %
\colorlet{reftext}{figNote}             %

\colorlet{dsbg}{groupbg}      \colorlet{up}{figBlue}       \colorlet{down}{figNote}
\colorlet{tableblue}{palBlue} \colorlet{refgray}{groupbg}  \colorlet{llmbg}{oursbg}
\colorlet{hlbg}{oursbg}       \colorlet{flagbg}{oursbg}    \colorlet{llmtext}{figBlue}
\colorlet{llmbase}{figBlue}   \colorlet{hlbase}{figBlue}   \colorlet{dropbase}{figBlue}
\colorlet{vebase}{palBlue}    \colorlet{vebg}{palBlue!10!white} \colorlet{vetext}{palBlueDk}
\colorlet{bgc}{figBlue}       \colorlet{tgc}{figWarmDk}    \colorlet{modelband}{figInk}

\newcommand{\tabstyle}{%
  \footnotesize
  \setlength{\tabcolsep}{2.5pt}%
  \renewcommand{\arraystretch}{1.0}%
  \setlength{\aboverulesep}{0pt}%
  \setlength{\belowrulesep}{0pt}%
  \setlength{\extrarowheight}{1.6pt}%
}
\let\tabcompact\tabstyle

\newcommand{\grouprow}[3]{\rowcolor{groupbg}\multicolumn{#1}{l}{\textit{#2}\enspace{\color{notegray}#3}}}

\newcommand{\dnote}[1]{{\scriptsize\textcolor{notegray}{#1}}}

\newcommand{\swatch}[1]{\textcolor{#1}{\rule{0.62em}{0.62em}}}
\newcommand{\hmap}[1]{\adjustbox{valign=c,margin=0pt 1.6pt}{\includegraphics{strips/#1.pdf}}}
\newcommand{\pct}[1]{\dnote{(#1)}}
\newlength{\numw}
\newlength{\vpad}
\newcommand{\vstrut}{\rule[-\vpad]{0pt}{\dimexpr\fontcharht\font`0+2\vpad\relax}}
\newcommand{\nbox}[2]{{\setlength{\fboxsep}{1.15pt}\colorbox{#1}{\makebox[\numw][c]{\vstrut#2}}}}
\newcommand{\nhead}[2]{{\setlength{\fboxsep}{1.15pt}\colorbox{#1}{\makebox[\numw][c]{\vstrut#2}}}}

\definecolor{takeawayblue}{HTML}{1F5AA6} %
\colorlet{cvprpurple}{takeawayblue}
\newtcolorbox{takeaway}{
    colback=takeawayblue!5!white,
    colframe=takeawayblue,
    boxrule=0.7pt,
    arc=1.5mm,
    left=6pt,
    right=6pt,
    top=5pt,
    bottom=5pt,
    boxsep=0pt,
    before upper={
        \noindent
        \textbf{\textcolor{takeawayblue}{Takeaway.}}\enspace
    }
}

\definecolor{darkgreen}{HTML}{005e19}
\definecolor{darkblue}{HTML}{240394}

\title{Beyond Object-Centric Explanations: A Mechanistic View of Spatial Reasoning in Vision-Language Models}

\author{
Jie Cai$^{1}$\thanks{Email: \texttt{caijie@gatech.edu}.} \quad \quad
Jingcheng Niu \quad
Cong Wang$^{2}$ \quad
Zhejian Zhou$^{3}$\\
Xi Ye$^{4}$ \quad
Fan Yang$^{5}$ \quad
Jesse Thomason$^{1}$\\[6pt]
{\normalsize
$^{1}$Georgia Institute of Technology \enspace$\cdot$\enspace
$^{2}$University of Pennsylvania}\\
{\normalsize
$^{3}$University of Southern California \enspace$\cdot$\enspace
$^{4}$University of Alberta \enspace$\cdot$\enspace
$^{5}$Wake Forest University}\\[4pt]
}

\makeatletter
\newcommand*{\addFileDependency}[1]{%
  \typeout{(#1)}%
  \@addtofilelist{#1}%
  \IfFileExists{#1}{}{\typeout{No file #1.}}%
}
\makeatother
\newcommand*{\myexternaldocument}[1]{%
  \externaldocument{#1}%
  \addFileDependency{#1.tex}%
  \addFileDependency{#1.aux}%
}
\myexternaldocument{supp_cong}

\begin{document}

\maketitle

\begin{abstract}
We peek into the inner workings of vision-language models (VLMs) and provide a mechanistic account of how they perform \emph{spatial reasoning}, a foundational yet little-understood capability. Building on these insights, we control, head by head, how much of the image the model sees, cutting the visual KV cache to less than 30\% of its full size without losing accuracy.
Through region-level interventions on positional encodings and attention flow, we reveal distinct contributions of target-object positional encodings and background-token interactions across the vision encoder (VE) and the large language model (LLM).
Interactions among background tokens supply the spatial context needed for reasoning, and the LLM reads this information through sparse, specialized attention heads.
Across different VLMs, restricting the selected 2.4--19.6\% of heads to background-only or target-only visual access preserves near-full accuracy.
Building on these findings, we propose a head-specific visual KV compression method, which keeps the complete visual context for the identified background heads and compresses the visual KV for the remaining heads instead of applying the same token budget to every head. 
Our method maintains accuracy on both spatial reasoning and general vision-language benchmarks while retaining less than 30\% of visual KV entries. 
Our results provide insights into the spatial reasoning mechanisms in VLMs that directly translate to more efficient inference. \footnote{
Code will be made publicly available at
\url{https://github.com/JcaiJcai/SpatialXAI}
upon acceptance.}
\end{abstract}
\vspace{-2mm}

\begin{figure}[!t]
  \centering
  \includegraphics[width=0.99\linewidth]{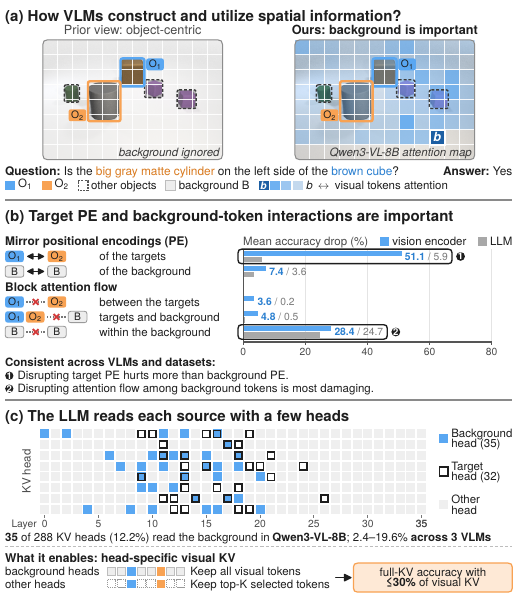}
  \vspace{-2mm}
  \caption{\textbf{Spatial reasoning relies on target object positional encodings (PE) and background interactions.}
(a) We examine tokens beyond the objects; shading indicates attention weights.
(b) Mean accuracy drops across three VLMs (Qwen3-VL-8B, InternVL3-8B, Gemma~4 E4B) on CLEVR-Spatial and What's Up. In both the VE and LLM, reflecting target PE is more disruptive than reflecting background PE; blocking background-background attention causes the largest accuracy drop.
(c) A small, source-specific head set preserves near-full accuracy. Preserving full visual KV for background heads and a compact subset for others preserves accuracy with under 30\% of visual KV entries.}
  \label{fig:teaser}
  \vspace{-5mm}
\end{figure}

\section{Introduction}
Spatial reasoning~\citep{zheng2025multimodalspatialreasoninglarge} is a fundamental VLM capability that requires identifying relevant entities, determining spatial relationships, and reasoning over these relationships to answer questions.
Recent VLMs have shown progress in understanding spatial relations~\citep{chen2024spatialvlm}, estimating spatial quantities~\citep{chen2026sdvlm}, and performing compositional spatial reasoning~\citep{lee2026multihopspatial}.
As VLMs become widely used, understanding how they reason about space becomes increasingly important for trusting their behaviors and improving their capabilities~\citep{chen2025spatialreasoninghardvlms}. However, we still know relatively little about the principles and mechanisms that govern spatial reasoning.

Recent mechanistic studies have begun to open this black box, but have largely focused on the queried objects.
\citet{li2026reading} show that object representations can encode relative spatial relations, \citet{assouel2026visual} identify a spatial-indexing mechanism through which models use an object's position to bind it to its attributes, and \citet{kang2026linear} find that an object's location can be isolated in the activation of its text token and that editing it changes the model's spatial judgment.
These studies examine how positional information is attached to the target objects (Fig.~\ref{fig:teaser}a).
However, this object-centric perspective overlooks the role of the remaining visual content, which we refer to as the \emph{background}, in spatial reasoning.
In particular, it remains unclear whether the background outside the queried objects contributes to spatial reasoning.
To investigate this gap, we focus on how spatial relation grounding is performed by VLMs that combine a ViT encoder with an LLM, and ask two questions:%

\vspace{-2mm}
\begin{enumerate}[leftmargin=2em, itemsep=0em, topsep=0.4em, parsep=0pt]
\item What role do background tokens play in spatial reasoning beyond target-object tokens?
\item How is spatial information constructed and propagated through target-object and background tokens, and how does the LLM leverage information from these different kinds of visual tokens?
\end{enumerate}
\vspace{-2mm}

To answer these questions, we combine controlled CLEVR-Spatial and real-world spatial reasoning datasets, perturb region-level visual positional encodings and attention flows, and identify sparse LLM head sets that preserve access to particular visual sources.
We test the practical value through visual KV compression on a broad range of spatial benchmarks.
Our analysis leads to three key findings:

\textbf{Finding 1 (Sec.~\ref{sec:visionencoder}): Spatial reasoning relies on target object positional encodings and background interactions.}
Spatial reasoning is particularly sensitive to the target objects' positions in the vision encoder (VE).
When blocking visual attention interactions, we observe the opposite pattern: disrupting background-background attention causes greater degradation than blocking target-target attention in both the VE and LLM. In the VE, blocking background-background attention yields the lowest accuracy among three spatial relationships across three VLMs (Fig.~\ref{fig:teaser}b).

\textbf{Finding 2 (Sec.~\ref{sec:llmsearchheads}): A sparse subset of LLM heads preserves spatial reasoning performance through selective visual access.}
We introduce a differentiable head-mask search with source-conditioned sufficiency objectives to identify \emph{background heads} and \emph{target heads}.
Across three VLMs, allowing only 2.4--19.6\% of candidate heads to access the background or the target source preserves near-full performance (Fig.~\ref{fig:teaser}c).
Furthermore, at the same head and visual-token budgets, our identified background heads outperform those selected by alternative methods.

\textbf{Finding 3 (Sec.~\ref{sec:efficientspatialreasoning}): The identified background heads guide efficient visual KV compression.}
We apply the background heads identified on CLEVR-Spatial to nine benchmarks, retaining complete visual KV for these heads and a compact shared visual-token subset for the remaining heads.
Across five spatial and four general vision-language benchmarks, our method maintains accuracy comparable to the uncompressed model while retaining only 15-30\% of visual KV entries.
These results extend beyond relation grounding to viewpoint selection and mental rotation, demonstrating how mechanistic findings can guide efficient VLM inference.

\section{Background and Related Work}

\begin{figure*}[t]
    \centering
    \includegraphics[width=0.99\linewidth]{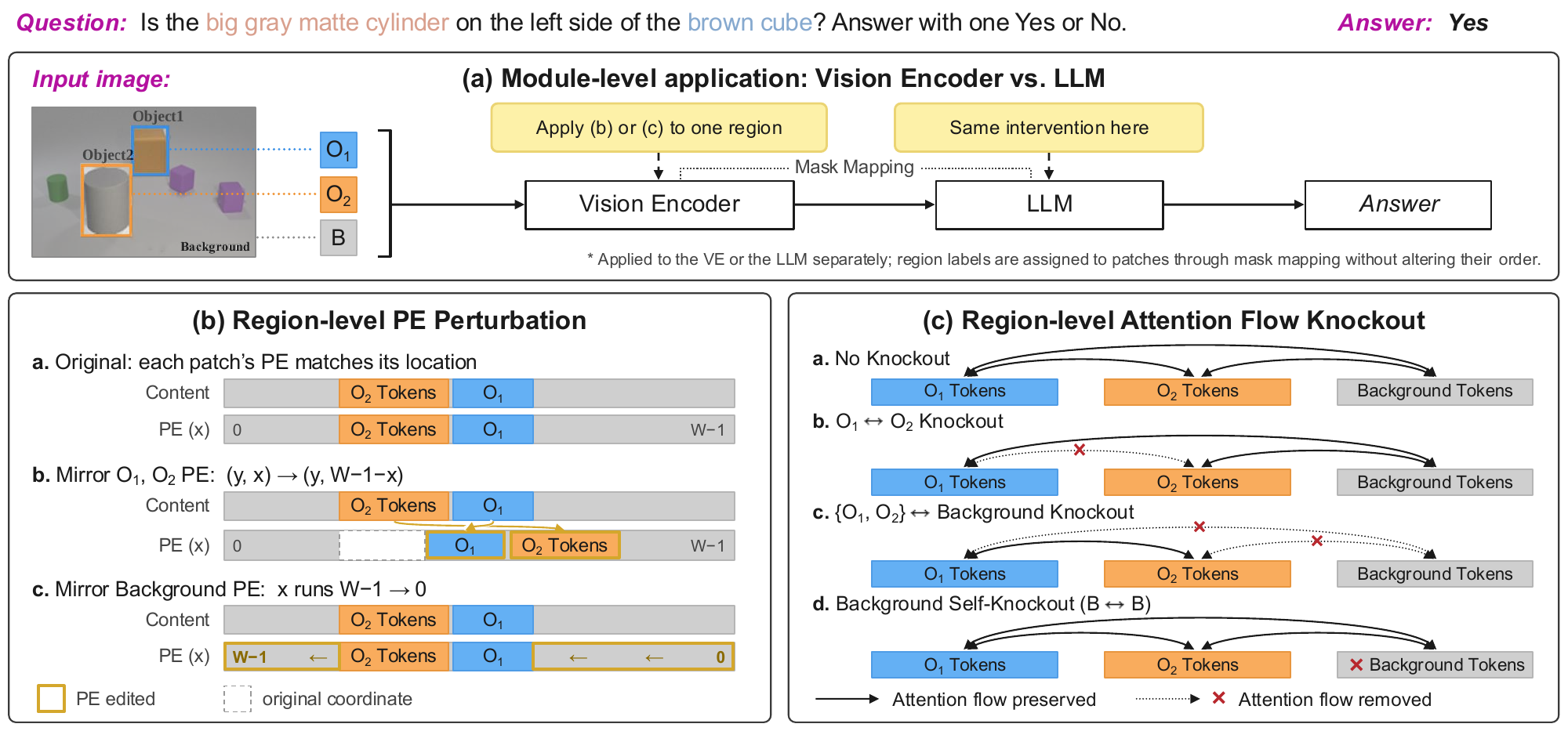}
    \vspace{-1mm}
    \caption{\textbf{Region-level positional and attention-flow interventions for VLMs.}
(a) Visual tokens are divided into target-object groups ($O_1$, $O_2$) and background tokens ($B$).
Region masks map these groups to tokens in the vision encoder (VE) and LLM; interventions are applied to one module at a time.
(b) Positional intervention: target or background tokens receive mirrored position labels while their visual content and sequence order remain unchanged.
(c) Attention-flow knockout: attention is selectively blocked between the two targets ($O_1\leftrightarrow O_2$), between targets and background ($\{O_1, O_2\}\leftrightarrow B$), or among background tokens ($B\leftrightarrow B$).}
    \vspace{-1mm}
    \label{fig:attnflow}
\end{figure*}

\paragraph{VLM backbones and positional encoding.}
A typical VLM backbone (\eg, Qwen-VL and InternVL3) combines a vision transformer (ViT) encoder~\citep{dosovitskiy2020vit} with an autoregressive LLM, 
in which judging a spatial relation requires identifying the relevant objects and determining where they lie relative to one another: visual tokens encode image content, while positional encodings (PEs) provide the explicit spatial cues that relate them.
Qwen2.5-VL~\citep{Bai2025Qwen25VLTR} uses 2D RoPE in its VE and multimodal RoPE (MRoPE) in its LLM; Qwen3-VL~\citep{qwen3technicalreport} adds learned absolute position embeddings in its VE and interleaved MRoPE in its LLM; InternVL3~\citep{zhu2025internvl3} uses learned absolute position embeddings in its VE and 1D RoPE with variable visual position encoding (V2PE) in its LLM.
Absolute embeddings change the representations from which queries, keys, and values are computed, whereas RoPE modifies query-key similarities through position-dependent rotations, and these similarities determine how each head weights the value vectors of the tokens it can access.
\vspace{-2mm}
\paragraph{Mechanistic interpretability of VLMs.}
Interpretability studies examine how VLMs process and integrate visual and linguistic information across the VE and the LLM with the logit lens~\citep{neo2025towards,li2026reading}, linear probing~\citep{yu2025how,jin-etal-2025-exploring}, and attention-flow analysis~\citep{neo2025towards,zhang2025cross}.
For spatial representation and visual binding, \citet{assouel2026visual} identify content-independent spatial indices that bind objects to their attributes, together with heads that retrieve an object's index, select the target index, and retrieve the associated features, and \citet{kang2026linear} show that object locations are encoded as linear components of object-word activations and that intervening on them systematically alters spatial predictions.
At the level of visual tokens, \citet{fan2026visual} categorize tokens as sink, dead, or alive according to their content and computational behavior and show that pruning sink and dead tokens preserves performance, while visual token pruning methods keep a subset of visual tokens shared by all heads~\citep{sun2026ivcprune,huang2026nwa}.
In concurrent work, \citet{cui2026dualmechanismsspatialvariable} identify spatial-ordering mechanisms in both the vision encoder and LLM, showing that vision-derived spatial information extends into background tokens. Our work goes further by disentangling the roles of target and background tokens through positional encoding and attention-flow interventions, and revealing how specialized LLM heads access these visual sources.
\vspace{-2mm}
\paragraph{Spatial reasoning in VLMs and Visual Token Pruning.}
VLMs still struggle with complex spatial reasoning~\citep{zhang2025mllmsstrugglespatialunderstanding} and existing work improves this capability through spatial supervision, region-level grounding, and depth-aware representations~\citep{chen2024spatialvlm,cheng2024spatialrgpt,chen2026sdvlm}.
Existing methods reduce redundant visual tokens through token selection and aggregation~\citep{chen2024fastv,zhang2025sparsevlm,Shang_2025_ICCV,Yang_2025_CVPR,Alvar_2025_CVPR}.
Spatially aware token pruning methods further preserve spatial structure by retaining RoPE-derived spatial reference tokens~\citep{sun2026ivcprune}, or selecting representative tokens based on global context and information density and merging their neighborhood tokens~\citep{huang2026nwa}.
Other KV-cache compression methods allocate head-aware cache budgets using visual relevance from OCR-grounded heads~\citep{wang2025sparsemm} or modality preferences~\citep{li-etal-2025-madakv}, or head importance estimated by blocking visual-token access~\citep{Zhu_2026_CVPR}.

\section{Disentangling the Roles of Target and Background Tokens}
\label{sec:visionencoder}

\begin{figure*}[t]
\vspace{-2mm}
  \centering
  \includegraphics[width=0.92\textwidth]{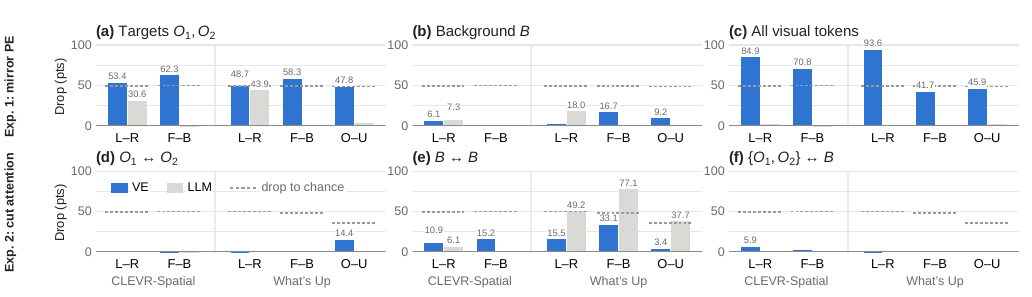}
  \vspace{-3mm}
  \caption{\textbf{Results of positional and attention-flow interventions in Qwen3-VL-8B.}
Bars show accuracy drops in percentage points when interventions are applied in the vision encoder (VE; blue) or the LLM (gray).
Dashed lines indicate the drop corresponding to chance accuracy.
Positional encodings are mirrored for (a) the two target objects, (b) the background, or (c) all visual tokens.
Attention is blocked (d) between the targets, (e) among background tokens, or (f) between targets and background.
Full results are provided in Tab.~\ref{tab:ve_llm_interventions_3vlms}.}
  \label{fig:mirror_cut}
  \vspace{-3mm}
\end{figure*}

Spatial relation grounding is the ability to identify and reason about spatial relationships (e.g., left/right, front/behind, distance, size) between visual entities from their geometric arrangement in 2D/3D space and the observer’s viewpoint. We investigate how it depends on explicit positional signals and interactions among visual tokens at the region level, including background tokens that seem uninformative in isolation,
by perturbing positional encodings and attention flow knockout (Fig.~\ref{fig:attnflow}a) separately in the VE and the LLM (Fig.~\ref{fig:attnflow}b).
We distinguish target-object tokens, which cover the queried objects and carry semantic evidence such as color, category, and shape, from background tokens, which correspond to the image regions outside the objects.

\subsection{Datasets and Evaluation Protocol}
\label{ssec:dataset}

\paragraph{CLEVR-Spatial.}
We construct CLEVR-Spatial, a spatial-relation grounding benchmark of CLEVR-style rendered scenes~\citep{johnson2017clevr}
whose randomized layouts and questions avoid confounds such as noisy backgrounds, shortcut cues, or dataset bias that may obscure our causal findings.
It contains 100 images with 4-8 objects varying in shape, size, color, and material, and 2,286 questions of two types: 1,182 Left-Right questions test horizontal relations and 1,104 Front-Behind questions test depth ordering.
Given an image and a query specifying two objects $A$ and $B$ and a candidate spatial relation $R$, the VLM predicts whether $R$ holds,
\begin{equation}
y=\mathrm{VLM}(\mathrm{Image},\mathrm{Query}(A, B, R))\in\{\text{Yes}, \text{No}\},
\end{equation}
for example, $\mathrm{Query}(A, B, R)=$ ``Is the big brown rubber cube to the right of the large gray rubber cylinder from the viewer's perspective? Answer with one word: Yes or No.'', with $A$ the big brown rubber cube, $B$ the large gray rubber cylinder, and $R=$ right.
We report accuracy, the proportion of predicted Yes/No answers that match the ground truth.
\vspace{-3mm}
\paragraph{What's Up.}
We also use the two-object subsets of What's Up~\citep{kamath2023s}, reformulated as two-choice questions such as ``Where is the wineglass in relation to the table? Answer with one word: on or under.''
Positional-encoding experiments use 953 Left--Right, 228 Front--Behind, and 370 Above--Below questions; attention-flow knockout uses 407 Left--Right, 214 Front--Behind, and 146 On--Under questions with manually verified masks.
We report accuracy as the proportion of predicted relations that match the ground truth.

\subsection{How Do Region-Level Positional Encodings Affect Spatial Reasoning?}
\label{ssec:pos_enc}

\begin{figure}[t]
\centering
\includegraphics[width=0.48\textwidth]{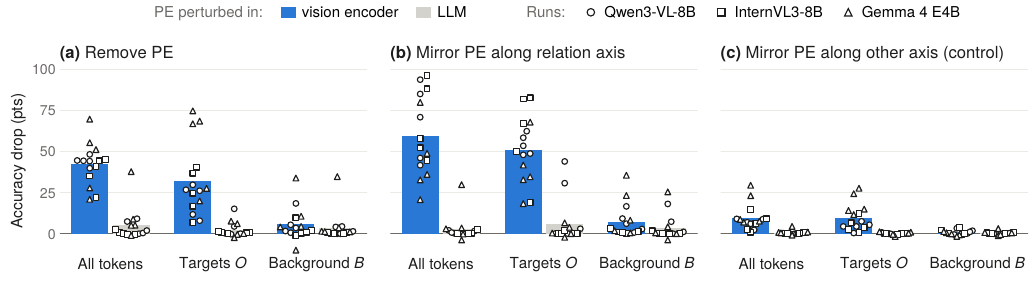}
\vspace{-6mm}
\caption{\textbf{Spatial reasoning depends on the targets' positional encodings in the VE.}
Accuracy drops when the PE of all visual tokens, the targets ($O$), or the background ($B$) is perturbed in the VE or the LLM.
The relation axis is X for L--R and Y for F--B and O--U; (c)~mirrors along the other axis as a control.
Each marker is one model on one relation--dataset pair (CLEVR-Spatial L--R, F--B; What's Up L--R, F--B, O--U); bars show the mean over 15 runs.}
\label{fig:pe_region}
\vspace{-2mm}
\end{figure}

We first ask at which stage explicit positional information influences spatial-relation predictions.
In the VE, \textsc{Remove} sets the learned absolute position embeddings to zero and computes visual self-attention without Vision-RoPE rotations.
\textsc{Reflect X/Y} keeps each patch's visual content and sequence position but assigns it the absolute positional embedding and Vision-RoPE coordinates of its horizontally or vertically mirrored grid location: on an $H\times W$ grid, $(y,x)\mapsto(y, W{-}1{-}x)$ or $(H{-}1{-}y, x)$ (Fig.~\ref{fig:attnflow}b).
We reflect all visual tokens, the targets only, or the background only.
In the LLM, the interventions modify only the MRoPE contribution to visual-to-visual attention, leaving the visual embeddings, text positions, and causal mask unchanged.

Fig.~\ref{fig:mirror_cut} shows that spatial judgments depend mainly on the targets' coordinates in the VE.
Mirroring the targets along the queried axis lowers accuracy to near or below chance (Fig.~\ref{fig:mirror_cut}a), whereas mirroring the background lowers it by at most 16.7 points (Fig.~\ref{fig:mirror_cut}b).
In the LLM, mirroring the targets lowers Left--Right accuracy to 68.4\% on CLEVR-Spatial and 55.2\% on What's Up but changes the other relations by at most 3\%.
The pattern holds across Qwen3-VL-8B, InternVL3-8B, and Gemma 4 E4B (Fig.~\ref{fig:pe_region}): mean drops exceed 20\% only when the targets' positional encodings are removed or mirrored along the relation axis in the VE (Fig.~\ref{fig:pe_region}a,b), whereas mirroring along the other axis causes smaller drops (Fig.~\ref{fig:pe_region}c).
Overall, for visual tokens (Fig.~\ref{fig:mirror_cut}c), spatial reasoning is more sensitive to VE positional encodings than to those in the LLM, consistent with the findings of \citet{zhang2025mllmsstrugglespatialunderstanding,cui2026dualmechanismsspatialvariable}.

\begin{takeaway}
Spatial reasoning relies heavily on the targets' positional encodings in the VE: mirroring them along the queried axis drives accuracy to near or below chance across three VLMs, whereas the background's positions and the LLM's positional encodings matter less.
\end{takeaway}

\subsection{Which Visual Interactions Affect Spatial Reasoning and Where?}
\label{ssec:attnflow}

\begin{table*}[t]
\centering
\vspace{-4mm}
\caption{\textbf{Spatial head sets searched in Sec.~\ref{sec:llmsearchheads} and accuracy under source-restricted access.}
Colored cells are selected heads, with layers from left to right and heads from top to bottom. 
Bg and Tg columns report test accuracy (\%) when selected heads retain full visual access and unselected heads access only the other source. Highlighted values match the identification source.
Full Acc.\ is the accuracy without any intervention.
\#Heads (\%) is the number of selected KV groups and their percentage of all candidates. Qwen3-VL-8B has 288 KV groups, InternVL3-8B has 112 KV groups, and Gemma~4 E4B IT has 336 query heads.
$^\dagger$The two-object subsets of What's Up.}
\label{tab:spatial-heads}
\tabstyle
\settowidth{\numw}{\textbf{100.00}}
\begin{tabular}{@{}l c l c c r@{\,}l l c c r@{\,}l@{}}
\toprule
\multirow{2}{*}{Condition} & \multirow{2}{*}{Full Acc.} & \multicolumn{5}{c}{\swatch{bgc}\; Heads identified with \texttt{keep-bg}} & \multicolumn{5}{c}{\swatch{tgc}\; Heads identified with \texttt{keep-tg}} \\
\cmidrule(lr){3-7}\cmidrule(l){8-12}
 & & Head map (layer $\rightarrow$) & \nhead{bgtint}{Bg} & \nhead{white}{Tg} & \multicolumn{2}{c}{\#Heads (\%)} & Head map (layer $\rightarrow$) & \nhead{white}{Bg} & \nhead{tgtint}{Tg} & \multicolumn{2}{c}{\#Heads (\%)} \\
\midrule
\grouprow{12}{Qwen3-VL-8B, relation-specific}{(36 layers $\times$ 8 KV heads)} \\
Left--Right & 100.00 & \hmap{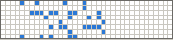} & \nbox{bgtint}{\textbf{99.16}} & \nbox{white}{97.48} & 33 & \pct{11.46} & \hmap{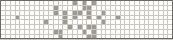} & \nbox{white}{97.48} & \nbox{tgtint}{\textbf{99.16}} & 32 & \pct{11.11} \\
Front--Behind & 100.00 & \hmap{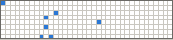} & \nbox{bgtint}{\textbf{100.00}} & \nbox{white}{86.49} & 7 & \pct{2.43} & \hmap{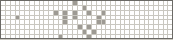} & \nbox{white}{98.20} & \nbox{tgtint}{\textbf{100.00}} & 20 & \pct{6.94} \\
\midrule
\grouprow{12}{Qwen3-VL-8B, dataset-specific}{(36 layers $\times$ 8 KV heads)} \\
CLEVR-Spatial & 98.28 & \hmap{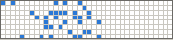} & \nbox{bgtint}{\textbf{98.28}} & \nbox{white}{98.28} & 35 & \pct{12.15} & \hmap{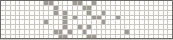} & \nbox{white}{98.28} & \nbox{tgtint}{\textbf{98.28}} & 32 & \pct{11.11} \\
What's Up$^\dagger$ & 85.83 & \hmap{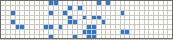} & \nbox{bgtint}{\textbf{87.50}} & \nbox{white}{74.17} & 34 & \pct{11.81} & \hmap{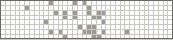} & \nbox{white}{71.67} & \nbox{tgtint}{\textbf{85.00}} & 30 & \pct{10.42} \\
\midrule
\grouprow{12}{InternVL3-8B, dataset-specific}{(28 layers $\times$ 4 KV heads)} \\
CLEVR-Spatial & 100.00 & \hmap{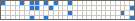} & \nbox{bgtint}{\textbf{99.57}} & \nbox{white}{61.21} & 16 & \pct{14.29} & \hmap{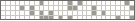} & \nbox{white}{92.24} & \nbox{tgtint}{\textbf{98.71}} & 22 & \pct{19.64} \\
What's Up$^\dagger$ & 83.33 & \hmap{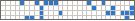} & \nbox{bgtint}{\textbf{83.33}} & \nbox{white}{73.33} & 22 & \pct{19.64} & \hmap{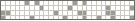} & \nbox{white}{69.17} & \nbox{tgtint}{\textbf{83.33}} & 22 & \pct{19.64} \\
\midrule
\grouprow{12}{Gemma 4 E4B IT, dataset-specific}{(42 layers $\times$ 8 query heads)} \\
CLEVR-Spatial & 73.71 & \hmap{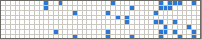} & \nbox{bgtint}{\textbf{73.71}} & \nbox{white}{51.72} & 36 & \pct{10.71} & \hmap{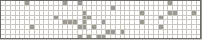} & \nbox{white}{50.43} & \nbox{tgtint}{\textbf{74.14}} & 32 & \pct{9.52} \\
What's Up$^\dagger$ & 80.83 & \hmap{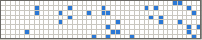} & \nbox{bgtint}{\textbf{85.83}} & \nbox{white}{63.33} & 32 & \pct{9.52} & \hmap{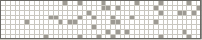} & \nbox{white}{64.17} & \nbox{tgtint}{\textbf{80.83}} & 40 & \pct{11.90} \\
\bottomrule
\end{tabular}
\end{table*}

We next ask whether spatial relations are computed through direct interactions between the queried objects or through contextualized visual representations that are integrated across the whole scene.
We perform targeted attention-flow knockout interventions that selectively disrupt information exchange among different groups of visual tokens (Fig.~\ref{fig:attnflow}c): (i)~between the two targets ($O_1\leftrightarrow O_2$); (ii)~between the targets and the background ($\{O_1, O_2\}\leftrightarrow B$); and (iii)~among background tokens ($B\leftrightarrow B$).

\begin{table}[t]
\centering
\caption{\textbf{Attention-flow knockout across different VLMs.}
Accuracy (\%) on CLEVR-Spatial Left--Right after blocking attention between the targets ($O_1{\leftrightarrow}O_2$), targets and background ($O{\leftrightarrow}B$), or background tokens ($B{\leftrightarrow}B$).
For each model, we run interventions only on questions that the full model answers correctly, so the full-model accuracy is 100.
\textbf{Bold}: lowest accuracy per model.}
\label{tab:cross_model_flow}
\tabstyle
\begin{tabular}{@{}lccccc@{}}
\toprule
Blocked & \makecell{Qwen2.5-\\VL-3B} & \makecell{SpaceQwen2.5-\\VL-3B} & \makecell{Qwen3-\\VL-4B} & \makecell{Qwen3-\\VL-8B} & \makecell{InternVL3-\\8B} \\
\midrule
\grouprow{6}{Vision encoder}{} \\
$O_1{\leftrightarrow}O_2$ & 99.90 & 100.00 & 100.00 & 99.06 & 93.78 \\
$O{\leftrightarrow}B$     & 99.50 & 99.40 & 99.40 & 93.77 & 64.72 \\
$B{\leftrightarrow}B$     & \textbf{51.70} & \textbf{51.10} & \textbf{51.10} & \textbf{88.65} & \textbf{55.71} \\
\midrule
\grouprow{6}{LLM}{} \\
$O_1{\leftrightarrow}O_2$ & 99.80 & 100.00 & 99.40 & 99.57 & 96.45 \\
$O{\leftrightarrow}B$     & 99.30 & 99.60 & 99.10 & 98.89 & 72.84 \\
$B{\leftrightarrow}B$     & 98.90 & 97.50 & 94.30 & 93.43 & 87.69 \\
\bottomrule
\end{tabular}
\vspace{-2mm}
\end{table}

Fig.~\ref{fig:mirror_cut} and Tab.~\ref{tab:cross_model_flow} show a consistent pattern: interactions among background tokens matter far more than direct interactions between the queried objects.
In Qwen3-VL-8B, blocking attention between the targets has a negligible effect in nearly all settings, except for What's Up On-Under in the VE, where accuracy changes by 14.4\% (Fig.~\ref{fig:mirror_cut}d). Blocking target-background attention reduces accuracy by at most 5.9\% (Fig.~\ref{fig:mirror_cut}f). In contrast, blocking background-background attention substantially degrades accuracy in both modules, with drops reaching 33.1\% in the VE and 77.1\% in the LLM (Fig.~\ref{fig:mirror_cut}e).
The pattern generalizes across five VLMs: on CLEVR-Spatial Left--Right, blocking background--background attention flow in the VE causes the largest accuracy drop, whereas blocking target--target attention flow has little effect, and the impact of blocking target-background attention flow varies across models (Tab.~\ref{tab:cross_model_flow}).

\begin{takeaway}
Interactions within background tokens contribute substantially to spatial relation grounding and should not be treated as redundant in the vision encoder or LLM.
We next examine whether LLM access to those background tokens is distributed across heads or concentrated in a subset (Sec.~\ref{sec:llmsearchheads}), guiding head-aware selective visual KV retention for efficient inference (Sec.~\ref{sec:efficientspatialreasoning}).
\end{takeaway}

\section{The LLM Reads Spatial Information with Specialized Heads}
\label{sec:llmsearchheads}

\subsection{Identifying Source-Specific Heads}
\label{ssec:identify_heads}

Building on Sec.~\ref{sec:visionencoder}, we ask how the LLM reads the two visual sources and identify attention heads that are sufficient to access each of them.
We identify \emph{spatial heads}, comprising \emph{background heads} and \emph{target heads}, through a differentiable search over binary head masks under a \emph{sufficiency} criterion: a sparse set of heads is selected if accuracy is preserved when only these heads access a given visual source.

\vspace{-2mm}
\paragraph{Source-conditioned masking.}
Rather than ablating a head entirely, we control only its access to one visual source $\mathcal S\in\{\mathrm{bg},\mathrm{tg}\}$, \ie the background or the target tokens.
We attach a binary mask $m_i\in\{0,1\}$ to each of the $N$ candidate heads $h_i$ and let $\mathcal H=\{h_i: m_i=1\}$ denote the selected subset.
A head with $m_i=1$ retains access to the source, whereas a head with $m_i=0$ has the source-token representations zeroed at its attention input.
This suppresses the source tokens' information in that head's keys and values while keeping these tokens in its attention softmax normalization.
We write $x^{\mathcal S}_{\mathcal H}$ for input $x$ under this intervention, in which only the heads in $\mathcal H$ can access the tokens of source $\mathcal S$.

\vspace{-2mm}
\paragraph{Differentiable search.}
Following prior work~\citep{bhaskar2024finding,niu-etal-2025-llama,de-cao-etal-2022-sparse,chen2026all}, we search over $\mathcal H$ using a Gumbel-sigmoid relaxation with a straight-through estimator.
For each head, we sample $s_i=\sigma\bigl((l_i-\log(\log U_1/\log U_2))/\tau\bigr)$ and set $m_i=[\mathbf{1}_{s_i>0.5}-s_i]_{\text{detach}}+s_i$, where $l_i$ is a learnable logit, $\tau$ a temperature, and $U_1,U_2\sim\mathrm{Uniform}(0,1)$. This relaxation gives a differentiable approximation of binary head selection while retaining binary masks in the forward pass.

\vspace{-2mm}
\paragraph{Sufficiency objective.}
For each source $\mathcal S$, we minimize the negative log-likelihood of the ground-truth answer $y^*$ under the intervention with a sparsity penalty on the masks:
\begin{equation}
\mathcal L^{\mathcal S}=-\mathbb E_{(x,y^*)}\bigl[\log P\bigl(y^*\mid x^{\mathcal S}_{\mathcal H}\bigr)\bigr]+\frac{\lambda}{N}\sum_{i=1}^{N}\sigma(l_i),
\end{equation}
where $\lambda$ trades off predictive performance and sparsity.
The first term requires the heads in $\mathcal H$ to provide the source information the answer needs; the second encourages a compact $\mathcal H$.
With the VLM weights frozen, we optimize $\mathcal L^{\mathrm{bg}}$ and $\mathcal L^{\mathrm{tg}}$ separately, yielding background heads and target heads.

\paragraph{Experimental Setup.}
We search for spatial heads in Qwen3-VL-8B, InternVL3-8B, and Gemma 4 E4B.
Masks operate on native KV head groups for Qwen3-VL-8B (288 groups) and InternVL3-8B (112 groups), with each mask shared by the corresponding query heads, and on individual query heads for Gemma (336 heads).
We split the data 80/10/10 into training, validation, and test sets, optimize the masks with AdamW for 20 epochs with $\tau=1$, choose $\lambda\in[0.1,12]$ and the learning rate in $[10^{-3},10^{-2}]$ by grid search, and select checkpoints by validation logit difference and the number of selected heads.

\subsection{Experimental Results}

\paragraph{Fewer than 20\% of spatial heads preserve near-full accuracy and are often source-specific.}
As shown in Tab.~\ref{tab:spatial-heads}, allowing fewer than 20\% of heads to access a given source costs at most 2 points relative to the full model.
The sparsest set retains 100\% Front-Behind accuracy in Qwen3-VL-8B with only 7 of 288 KV groups (2.4\%) accessing the background.
Keeping these sets fixed but swapping their source reduces accuracy sharply for InternVL3-8B's background heads on CLEVR-Spatial and Gemma 4 E4B's target heads, and moderately for Qwen3-VL-8B on What's Up.
Qwen3-VL-8B's CLEVR-Spatial heads are the exception, reaching 98.3\% with either source.

\begin{figure}[t]
\centering
\includegraphics[width=\linewidth]{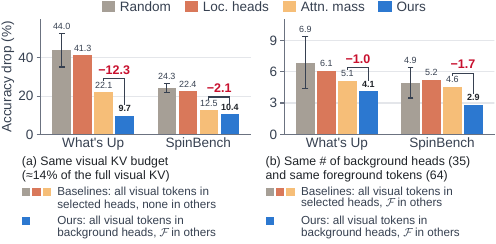}
\vspace{-6mm}
\caption{\textbf{Our background heads have the smallest accuracy drop.}
Accuracy drop of Qwen3-VL-8B relative to the unrestricted model (lower is better) when (a)~visual KV or (b)~the number of background heads and selected foreground tokens are the same across methods.
Red numbers give the reduction relative to the strongest baseline; error bars show the std over three random seeds.}
\label{fig:head_choice}
\vspace{-5mm}
\end{figure}

\paragraph{Searched heads outperform random, attention-based, and localization heads at matched budgets.}
We compare against three existing methods of choosing attention heads in Qwen3-VL-8B: random heads (three seeds), the heads that assign the most attention mass to the visual source, and localization heads~\citep{kang2025your} identified by high text-to-image attention mass and low spatial entropy. 
We compare the methods under two settings, and more experimental details are shown in Supp.~\ref{app:head_choice}.
In the first comparison (Fig.~\ref{fig:head_choice}a), the baselines select visual heads without separating the two sources: their selected heads see all visual tokens and the others see none, matching the visual KV budget of ours, where 35 background groups see all visual tokens and the others see only a shared subset $\mathcal F$ of 8 tokens.
Ours loses the least accuracy on both benchmarks.
In the second comparison (Fig.~\ref{fig:head_choice}b), every method selects 35 background heads based on the background region using their head selection strategy (i.e., for Attn. mass, we selected the heads that assign the most attention mass to the background). We use the same 64 foreground tokens $\mathcal F$ for all methods, so only the choice of background heads differs; our background head sets again achieve the best performance.

\begin{takeaway}
The results suggest a functional decoupling mechanism of spatial reasoning: target heads encode local semantic evidence tied to object tokens, while background heads carry information from the wider spatial visual context. Further, these heads comprise a sparse subset of attention heads, providing a basis for head-dependent visual KV retention during inference.
\end{takeaway}

\definecolor{incgreen}{RGB}{0,135,60}
\definecolor{decred}{RGB}{200,35,35}
\providecommand{\pctup}[1]{\pct{\textcolor{incgreen}{#1}}}
\providecommand{\pctdn}[1]{\pct{\textcolor{decred}{#1}}}

\begin{table*}[t]
\centering
\caption{\textbf{Accuracy and efficiency under visual KV compression.}
\textbf{Bold} and \underline{underline} mark the best and second best.
Acc. (\%): accuracy, with the change relative to the uncompressed Full KV baseline in parentheses (\textcolor{incgreen}{green}: increase; \textcolor{decred}{red}: decrease).
Tokens: average retained visual tokens per layer, with the fraction of Full KV (\%) in parentheses.
Latency (E2E, Prefill, Decode) in milliseconds; Thru.: throughput (generated tokens/s).
Ours retains 40 visual tokens of the shared foreground visual subset $\mathcal{F}$ for Qwen3-VL-8B and 8 for InternVL3-8B.}
\vspace{-0.5mm}
\label{tab:kv_main}
\tabstyle
\begin{tabular}{@{}l r@{\hspace{\tabcolsep}}l r@{\hspace{\tabcolsep}}l c c c c w{c}{0.4em} r@{\hspace{\tabcolsep}}l r@{\hspace{\tabcolsep}}l c c c c@{}}
\toprule
& \multicolumn{8}{c}{Qwen3-VL-8B} & & \multicolumn{8}{c}{InternVL3-8B} \\
\cmidrule(lr){2-9}\cmidrule(l){11-18}
Method & \multicolumn{2}{c}{Acc.$\uparrow$} & \multicolumn{2}{c}{Tokens\,$\downarrow$} & E2E\,$\downarrow$ & Prefill\,$\downarrow$ & Decode\,$\downarrow$ & Thru.\,$\uparrow$ & & \multicolumn{2}{c}{Acc.$\uparrow$} & \multicolumn{2}{c}{Tokens\,$\downarrow$} & E2E\,$\downarrow$ & Prefill\,$\downarrow$ & Decode\,$\downarrow$ & Thru.\,$\uparrow$ \\
\midrule
\grouprow{18}{CLEVR-Spatial}{($n$\,=\,2,286)} \\
IVC-Prune & \textbf{99.6} & \pct{$\pm$0.0} & 75.0 & \pct{50.0} & 100.4 & 56.7 & 43.7 & 34.3 &  & \underline{99.5} & \pctdn{$-$0.1} & \underline{896.0} & \pct{50.0} & 90.7 & \underline{70.8} & 19.9 & 50.3 \\
N\"uwa & 99.3 & \pctdn{$-$0.2} & \underline{71.9} & \pct{47.9} & 98.6 & \textbf{56.0} & 42.6 & 34.9 &  & 99.3 & \pctdn{$-$0.3} & 907.6 & \pct{50.6} & \textbf{84.7} & \textbf{65.2} & \underline{19.5} & 51.3 \\
Ours (w/o MGLP) & \underline{99.5} & \pct{$\pm$0.0} & \textbf{44.6} & \pct{29.7} & \underline{88.6} & 56.7 & \underline{32.0} & \underline{46.9} &  & \textbf{99.6} & \pct{$\pm$0.0} & \textbf{262.9} & \pct{14.7} & 92.4 & 79.8 & \textbf{12.6} & \textbf{79.5} \\
Ours (w/ MGLP) & \underline{99.5} & \pct{$\pm$0.0} & \textbf{44.6} & \pct{29.7} & \textbf{88.2} & \underline{56.3} & \textbf{31.9} & \textbf{47.1} &  & \textbf{99.6} & \pct{$\pm$0.0} & \textbf{262.9} & \pct{14.7} & \underline{86.0} & 73.4 & \textbf{12.6} & \underline{79.3} \\
\midrule
\grouprow{18}{What's Up}{($n$\,=\,4,958)} \\
IVC-Prune & \textbf{75.1} & \pctup{$+$0.2} & 200.9 & \pct{50.0} & 96.2 & \underline{63.4} & 32.8 & 33.8 &  & 73.2 & \pctup{$+$0.1} & \underline{1265.4} & \pct{48.7} & 157.8 & 104.1 & 53.7 & 48.2 \\
N\"uwa & 74.6 & \pctdn{$-$0.2} & \underline{193.1} & \pct{48.1} & 94.2 & \textbf{62.2} & 32.0 & 34.6 &  & 72.9 & \pctdn{$-$0.2} & 1316.3 & \pct{50.7} & 148.2 & \textbf{96.5} & 51.8 & 49.6 \\
Ours (w/o MGLP) & 74.9 & \pct{$\pm$0.0} & \textbf{120.0} & \pct{29.9} & \underline{89.3} & 65.0 & \textbf{24.3} & \textbf{45.8} &  & \textbf{73.9} & \pctup{$+$0.7} & \textbf{378.1} & \pct{14.5} & \underline{144.1} & 113.4 & \textbf{30.7} & \textbf{80.7} \\
Ours (w/ MGLP) & \underline{75.0} & \pctup{$+$0.1} & \textbf{120.0} & \pct{29.9} & \textbf{88.1} & 63.7 & \underline{24.4} & \underline{45.6} &  & \underline{73.7} & \pctup{$+$0.5} & \textbf{378.1} & \pct{14.5} & \textbf{133.2} & \underline{102.3} & \underline{30.8} & \underline{80.4} \\
\midrule
\grouprow{18}{SpinBench}{($n$\,=\,2,599)} \\
IVC-Prune & \textbf{69.0} & \pctup{$+$0.1} & 125.5 & \pct{50.0} & 179.5 & 80.2 & 99.3 & 31.7 &  & 65.5 & \pctdn{$-$1.1} & \underline{1642.1} & \pct{49.2} & 180.0 & \underline{132.7} & \underline{47.3} & 50.8 \\
N\"uwa & 68.2 & \pctdn{$-$0.7} & \underline{120.9} & \pct{48.2} & 254.0 & 133.8 & 120.2 & 30.3 &  & 65.9 & \pctdn{$-$0.8} & 1690.7 & \pct{50.7} & \textbf{167.9} & \textbf{120.1} & 47.8 & 52.2 \\
Ours (w/o MGLP) & \underline{68.9} & \pct{$\pm$0.0} & \textbf{75.3} & \pct{30.0} & \underline{126.8} & \underline{60.3} & \underline{66.5} & \underline{46.5} &  & \underline{66.8} & \pctup{$+$0.2} & \textbf{483.7} & \pct{14.5} & 188.0 & 157.3 & \textbf{30.7} & \textbf{80.5} \\
Ours (w/ MGLP) & 68.7 & \pctdn{$-$0.2} & \textbf{75.3} & \pct{30.0} & \textbf{124.7} & \textbf{59.7} & \textbf{65.0} & \textbf{46.6} &  & \textbf{66.9} & \pctup{$+$0.2} & \textbf{483.7} & \pct{14.5} & \underline{171.2} & 140.5 & \textbf{30.7} & \underline{79.9} \\
\bottomrule
\end{tabular}
\vspace{-3mm}
\end{table*}

\section{Source-Specific Spatial Heads for Efficient Spatial Reasoning}
\label{sec:efficientspatialreasoning}

\begin{figure}[t]
\centering
\includegraphics[width=0.45\textwidth]{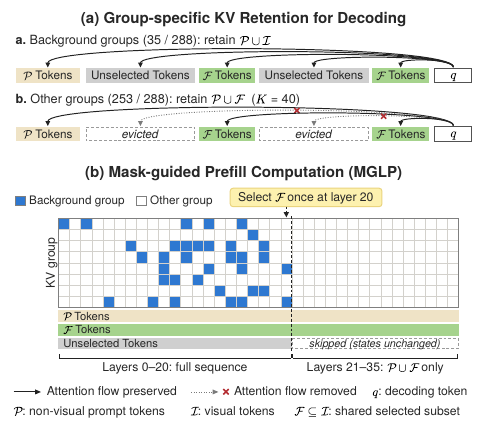}
\vspace{-2mm}
\caption{\textbf{Spatial-head-guided inference.}
(a)~During decoding, the background groups retain all visual tokens $\mathcal{I}$, whereas the other groups retain only a shared subset $\mathcal{F}\subseteq\mathcal{I}$; every group retains the non-visual tokens $\mathcal{P}$.
Arcs denote attention from the decoding token $q$ to the retained cache.
(b)~MGLP: the full sequence is processed up to the layer where $\mathcal{F}$ is selected; later layers without background groups process only $\mathcal{P}\cup\mathcal{F}$.
Shown for Qwen3-VL-8B (35 of 288 groups, $K{=}40$, layers~21--35 compact).}
\label{fig:spatial_head_efficiency}
\vspace{-4mm}
\end{figure}

Sec.~\ref{sec:llmsearchheads} identifies sparse spatial head sets that retain near-full accuracy under restricted background access.
We exploit this finding for efficient inference.
During prefill, late layers without background heads process only a shared set of foreground visual tokens and the non-visual tokens (Fig.~\ref{fig:spatial_head_efficiency}); during decoding, the background heads keep the complete visual KV cache, whereas the other heads keep this subset.

\subsection{Spatial-Head-Guided Efficient Inference}
\label{sec:head_guided_inference}

\paragraph{Group-specific KV retention during decoding.}
Only the background heads keep the complete visual KV cache, whereas all other heads keep a small shared subset of visual tokens.
We apply the background heads $\mathcal{H}^{\mathrm{bg}}$ identified on CLEVR-Spatial (Sec.~\ref{ssec:identify_heads}) and fix them for all benchmarks: 35 of the 288 KV groups in Qwen3-VL-8B and 16 of the 112 in InternVL3-8B.
Retention is decided per KV group because under grouped-query attention (GQA), all query heads of a group read the same keys and values.
Let $\mathcal{I}$ and $\mathcal{P}$ denote the visual and non-visual prompt tokens, and let $\mathcal{F}\subseteq\mathcal{I}$ be a shared subset of $k=\min(K,|\mathcal{I}|)$ visual tokens, where $K$ counts tokens over all input images ($K{=}40$ for Qwen3-VL-8B and $K{=}8$ for InternVL3-8B).
For decoding, KV group $g$ in layer $\ell$ then keeps the keys and values of
\begin{center}
\vspace{-8mm}
    \begin{equation}
\mathcal{R}_{\ell,g}=
\begin{cases}
\mathcal{P}\cup\mathcal{I}, & (\ell,g)\in\mathcal{H}^{\mathrm{bg}},\\
\mathcal{P}\cup\mathcal{F}, & (\ell,g)\notin\mathcal{H}^{\mathrm{bg}}.
\end{cases}
\label{eq:visual_kv_retention}
\end{equation}
\vspace{-8mm}
\end{center}
\paragraph{Shared foreground visual subset $\mathcal{F}$.}
We select approximate foreground tokens $\mathcal{F}$ once at layer~20 without requiring object masks, using a two-stage value-based procedure adapted from IVC-Prune~\citep{sun2026ivcprune}.
First, we score visual tokens by their similarity to text prompt tokens.
For each text position and KV group, we compute scaled dot products between its value vector and the value vectors of all visual tokens.
We apply softmax over visual positions, then average the resulting scores across all text tokens.
The highest-scoring $1\%$ visual tokens become anchors, which provide additional value vectors for the second scoring stage.
Second, we repeat the same computation using both the text-token vectors and the anchor vectors, with equal weight per vector and KV group.
The top-$K$ highest-scoring visual positions form $\mathcal{F}$.

\paragraph{Mask-guided prefill (MGLP).}
Both models process all visual tokens up to layer~20, where $\mathcal{F}$ is selected.
For each subsequent layer, we use the background-head mask to determine whether the full visual sequence is needed.
If a layer contains no selected background KV group, it processes only the non-visual tokens $\mathcal{P}$ and the selected visual tokens $\mathcal{F}$, reducing computation across the entire layer.
The omitted visual tokens are not updated in these layers; their hidden states are preserved and restored when a later layer requires the full sequence.
Otherwise, the layer processes all tokens.

\subsection{Experiments and Results}

\begin{figure}[t]
\centering
\vspace{-1mm}
\includegraphics[width=0.9\linewidth]{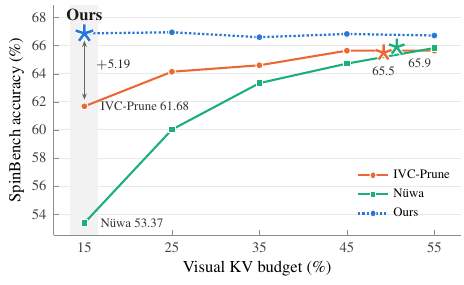}
\vspace{-3mm}
\caption{\textbf{Accuracy under matched visual KV budgets} on SpinBench with InternVL3-8B at budgets 15\%, 25\%, 35\%, 45\%, and 55\%. Stars mark the configurations and results reported in Tab.~\ref{tab:kv_main}.}
\label{fig:budget_matched}
\vspace{-4mm}
\end{figure}

\begin{figure}[t]
  \centering
  \includegraphics[width=\linewidth]{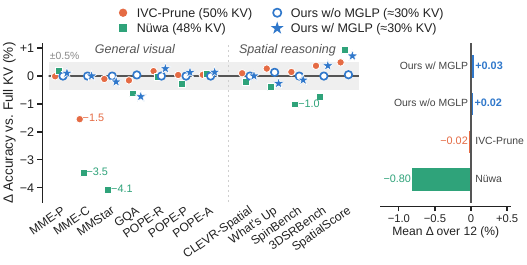}
  \vspace{-6mm}
\caption{\textbf{Performance on Qwen3-VL-8B relative to Full KV on four general VQA and five spatial reasoning benchmarks.}
Left: score differences (method minus Full KV), where positive values indicate better performance and the grey band denotes differences within $\pm0.5$ points. The nine benchmarks yield 12 evaluation settings because MME reports perception and cognition separately, and POPE reports random, popular, and adversarial splits. POPE is evaluated using F1 score.
Right: the mean score difference across these 12 settings.
Both variants of our method match Full KV on average using only $\approx30\%$ of visual KV, with the MGLP variant achieving the lowest end-to-end latency on all benchmarks.}
  \vspace{-4mm}
  \label{fig:per_benchmark_acc}
\end{figure}

We compare our method with Full KV, IVC-Prune~\citep{sun2026ivcprune}, and N\"uwa~\citep{huang2026nwa} on Qwen3-VL-8B and InternVL3-8B.
We use 4 general VQA benchmarks~\citep{chen2024are,fu2026mme,hudson2019gqa, li-etal-2023-evaluating} and 5 spatial reasoning benchmarks: CLEVR-Spatial, What's Up~\citep{kamath2023s}, SpinBench~\citep{zhang2026spinbench}, 3DSRBench~\citep{Ma_2025_ICCV}, and SpatialScore~\citep{wu2026spatialscore}.
We report prefill and decoding latency to isolate the effects of group-specific KV retention and MGLP (Tab.~\ref{tab:kv_main}).
\vspace{-2mm}
\paragraph{Full-KV accuracy with smaller visual KV cache.}
As shown in Tab.~\ref{tab:kv_main}, our method compresses the visual KV cache by 2.8--6.9$\times$ without sacrificing accuracy, whereas IVC-Prune and N\"uwa reach comparable accuracy at about 2$\times$ compression.
Our accuracy stays within $-0.1$ to $+0.6$ points of Full KV on all spatial benchmarks (Tab.~\ref{fig:per_benchmark_acc}).
Because the baselines run at their default budgets, which are 3.4--3.5$\times$ ours on SpinBench with InternVL3-8B, we also compare all three methods at matched budgets of 15--55\% of the visual KV entries (Fig.~\ref{fig:budget_matched}).
Our accuracy remains stable across budgets, while both baselines degrade as the budget shrinks.
At the 15\% budget, ours exceeds IVC-Prune by 5.2 points and N\"uwa by 13.5 points, and it is still more accurate than either baseline.
This robustness comes from our head-level design.
The budget only sets how many visual tokens the non-background heads keep, and the background heads always keep all of them.
In the baselines, all heads share one token set, so a smaller budget also removes visual tokens from the heads that are sensitive to the background.

\vspace{-1mm}

\vspace{-2mm}
\paragraph{Smaller KV budget, faster prefill and decoding.}
Compressing the visual KV cache directly speeds up decoding: the average latency is about 1.4$\times$ faster on Qwen3-VL-8B and up to 1.8$\times$ faster on InternVL3-8B.
MGLP further accelerates prefill by skipping the unselected visual tokens in layers without background groups, giving our method the lowest end-to-end (prefill + decode) latency in almost every dataset. It cuts prefill latency by about 20\% on InternVL3-8B and Qwen3-VL-8B.
Although this layer skipping strategy approximates the prefill process, it costs little accuracy, changing by at most 0.3 points on the spatial benchmarks compared with our method without MGLP.

\begin{tcolorbox}[
    colback=cvprpurple!5!white,
    colframe=cvprpurple,
    boxrule=0.7pt,
    arc=1.5mm,
    left=6pt,
    right=6pt,
    top=5pt,
    bottom=5pt,
    boxsep=0pt
]
\noindent
\textbf{\textcolor{cvprpurple}{Takeaway.}}
Spatial heads provide actionable guidance for efficient inference. 
Preserving only a few heads responsible for full visual context while aggressively compressing redundant visual KV retains spatial reasoning ability and general visual ability while reducing computational cost.
\end{tcolorbox}

\section{Conclusion}

We studied the mechanism of spatial reasoning in VLMs that pair a ViT encoder with an autoregressive LLM.
Our findings reveal distinct contributions from target-object positional encodings and background-token interactions.
The LLM accesses target and background visual sources through sparse head sets that often exhibit source-specific roles, providing a practical visual KV compression principle:
retain full visual KV for the identified background heads and a small shared visual subset for the remaining heads.
Our method preserves spatial and general vision-language performance while reducing the visual KV budget by more than 70\%.
Our findings motivate tracing spatial reasoning from background interactions to answer formation, opening a path toward identifying the critical computational pathways that reliable and efficient spatial inference must preserve.

\section*{LLM Usage Statement}
In this work, we used generative AI tools (ChatGPT and Claude) to assist with figure layout, writing, and modifying experimental code, including Codex for generating object masks for the What’s Up dataset. All generated masks used in our experiments were manually reviewed. We also used generative AI tools to discuss experimental results. GPT-4o-mini was used in the evaluation of the efficiency experiments in Sec. 5. All AI-assisted outputs were reviewed and verified by the authors. We take responsibility for the final content of this work, including text, claims, or artifacts produced with the aid of generative AI.
\makeatletter
\edef\@currentlabel{\arabic{section}}\label{count:section}%
\edef\@currentlabel{\arabic{figure}}\label{count:figure}%
\edef\@currentlabel{\arabic{table}}\label{count:table}%
\edef\@currentlabel{\arabic{equation}}\label{count:equation}%
\makeatother

{
    \small
    \bibliographystyle{ieeenat_fullname}
    \bibliography{main}
}

\clearpage
\setcounter{page}{1}
\maketitlesupplementary

\startcontents[appendix]

\begin{center}
    \Large{Contents}
\end{center}

\printcontents[appendix]{}{1}{}

\section{Limitations}

Our analysis focuses on the Qwen family VLMs, InternVL3-8B and Gemma 4 E4B IT, composed of a dedicated vision encoder and a separate autoregressive language decoder. Therefore, our findings may not directly generalize to other architectures such as ViLT-style models~\citep{kim2021vilt}, where visual and language inputs are processed within a shared transformer stack without an explicit vision encoder. Nevertheless, the proposed mechanistic methods could extend to other architectures with different visual backbones. Establishing the extent to which our findings generalize across broader classes of VLM architectures remains an important direction for future work. Efficiency results are measured on H100 GPUs, and speedups may vary with hardware and attention implementations.

\section{Broader Impact}

VLMs are increasingly used in settings where spatial understanding affects reliability and safety, such as robotics and autonomous navigation. This work aims to support more responsible deployment of such systems by providing a mechanistic account of how VLMs form and use spatial information. 
Our analysis also offers insights for designing more efficient spatial reasoning methods that preserve critical visual evidence while reducing computation with minimal loss in accuracy.

\section{CLEVR-Spatial Construction Details}

\begingroup

\captionsetup[subfigure]{
    font=footnotesize,
    labelfont=normalfont,
    textfont=normalfont,
    justification=raggedright,
    singlelinecheck=false,
    skip=5pt
}
\captionsetup[figure]{
    labelfont=normalfont,
    textfont=normalfont
}

\newcommand{\exampleimageheight}{}
\edef\exampleimageheight{\the\dimexpr 0.31\linewidth\relax}  %

\providecommand{\exampleimage}[1]{}
\renewcommand{\exampleimage}[1]{%
    \begin{minipage}[c][\exampleimageheight][c]{\linewidth}
        \centering
        \includegraphics[
            width=\linewidth,
            height=\exampleimageheight,
            keepaspectratio
        ]{#1}
    \end{minipage}\par
}

\begin{figure}[!htb]
    \centering

    \begin{subfigure}[t]{0.48\linewidth}
        \centering
        \exampleimage{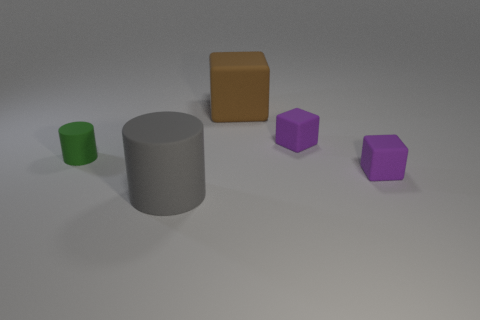}
        \caption[Left--Right: True]{Left--Right.\\[3pt]
        Prompt: Is the big brown rubber cube to the right of
        the large gray rubber cylinder from the viewer's perspective?\\[3pt]
        Gold answer: \texttt{True}}
    \end{subfigure}\hfill
    \begin{subfigure}[t]{0.48\linewidth}
        \centering
        \exampleimage{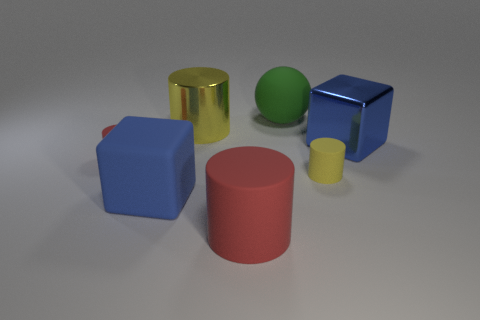}
        \caption[Left--Right: False]{Left--Right.\\[3pt]
        Prompt: Is the big red rubber cylinder on the right side
        of the large blue shiny cube?\\[3pt]
        Gold answer: \texttt{False}}
    \end{subfigure}

    \vspace{6pt}
    \begin{subfigure}[t]{0.48\linewidth}
        \centering
        \exampleimage{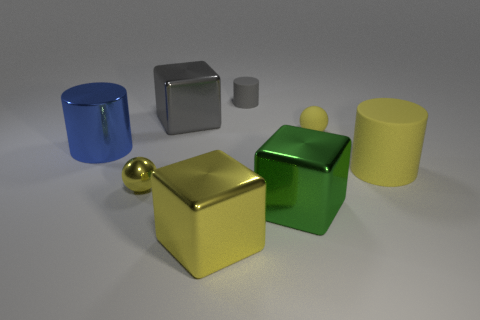}
        \caption[Front--Behind: True]{Front--Behind.\\[3pt]
        Prompt: Is the big yellow shiny block positioned in front
        of the small gray matte cylinder?\\[3pt]
        Gold answer: \texttt{True}}
    \end{subfigure}\hfill
    \begin{subfigure}[t]{0.48\linewidth}
        \centering
        \exampleimage{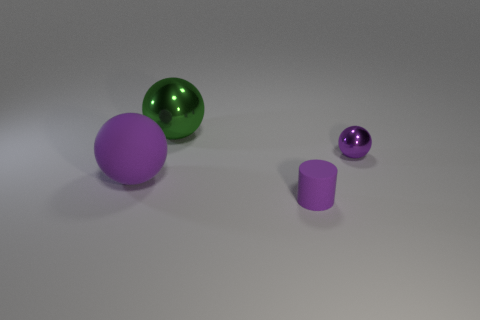}
        \caption[Front--Behind: False]{Front--Behind.\\[3pt]
        Prompt: Is the large green metal ball in front of
        the large purple matte sphere?\\[3pt]
        Gold answer: \texttt{False}}
    \end{subfigure}

    \caption{Representative CLEVR-Spatial examples for Left--Right
    and Front--Behind relation grounding.}
    \label{fig:appendix-clevr-examples}
\end{figure}
\endgroup

\paragraph{Scene generation.}
Scenes are rendered at $480\times320$ pixels, with an average of 5.61 objects per scene.
Object attributes are sampled from three shapes (cube, sphere, cylinder), eight colors (gray, red, blue, green, brown, purple, cyan, yellow), two materials (rubber, metal), and two sizes (small, large).
Objects are placed on a ground plane using jittered grid locations or uniformly sampled coordinates.
The renderer enforces a minimum inter-object clearance of 0.4 Blender units, a minimum projected separation of 0.6 units along the camera-relative left--right and front--behind axes,
and at least 300 visible pixels per object.
Camera and lighting positions are randomly perturbed.
Annotations include object attributes, 3D and image-space coordinates, segmentation masks, bounding boxes, and pairwise spatial relations.

\paragraph{Relation annotation.}
For each ordered object pair, the relative 3D displacement is projected onto the camera-relative left, right, front,
and behind direction vectors.
A relation holds when the corresponding projection exceeds 0.1.
Above and below relations are excluded from both annotations and question generation.

\paragraph{Question generation.}
Questions describe objects by size, color, material, and shape,
using multiple templates and lexical synonyms.
Each functional program uniquely identifies the reference object, retrieves objects satisfying the queried relation,
and checks for a match to the target description.
Each program therefore traverses exactly one spatial-relation edge.
For every positive question, a paired negative is constructed by swapping the two objects while retaining the queried relation.
The resulting subsets contain 591 positive and 591 negative Left--Right questions, and 552 positive and 552 negative Front--Behind questions.
Figs.~\ref{fig:appendix-clevr-examples}a and~\ref{fig:appendix-clevr-examples}b show a positive and a negative Left--Right question, and Figs.~\ref{fig:appendix-clevr-examples}c and~\ref{fig:appendix-clevr-examples}d the same for Front--Behind.

\section{Additional Results of Sec.~\ref{sec:visionencoder}: Disentangling the Roles of Target and Background Tokens}
\label{app:addfinding1_results}

\definecolor{dropbase}{HTML}{6996DA}
\begin{table*}[t]
\centering
\caption{\textbf{Positional-encoding perturbation (a) and attention-flow knockout (b) in the VE vs.\ the LLM.}
Accuracy (\%) of Qwen3-VL-8B, InternVL3-8B and Gemma~4 E4B IT; each row is one spatial relation (L--R / F--B / O--U: Left--Right / Front--Behind / On--Under).
(a) Positional encodings are removed, or spatial coordinates are mirrored, for all visual tokens (All), the targets (O), or the background (B); patch content and token order remain unchanged.
(b) Attention is blocked between the targets and the background ($O$--$B$: $\{O_1,O_2\}\!\leftrightarrow\!B$), between the two targets ($O$--$O$: $O_1\!\leftrightarrow\!O_2$), or within the background ($B$--$B$).
Shading grows linearly with the drop from the full model of the same model and block; \textbf{bold}: drop of more than 20 points.
(a) and (b) use different What's Up splits, hence the two full-model columns (gray text).}
\label{tab:ve_llm_interventions_3vlms}
\tabcompact
\setlength{\tabcolsep}{3.3pt}
\renewcommand{\arraystretch}{1.08}
\begin{tabular}{@{}l l >{\color{black!55}}c ccc ccc ccc @{\hspace{12pt}} >{\color{black!55}}c >{\color{black!55}}c ccc@{}}
\toprule
 & & \multicolumn{10}{c}{\textbf{(a) Positional-encoding perturbation}} & \multicolumn{5}{c}{\textbf{(b) Attention-flow knockout}} \\
\cmidrule(lr){3-12}\cmidrule(l){13-17}
 & & \multicolumn{1}{c}{\multirow{2}{*}{Full}} & \multicolumn{3}{c}{Remove} & \multicolumn{3}{c}{Reflect X} & \multicolumn{3}{c}{Reflect Y}
 & \multicolumn{1}{c}{\multirow{2}{*}{Full}} & \multicolumn{1}{c}{\multirow{2}{*}{Chance}} & \multicolumn{3}{c}{Blocked flow} \\
\cmidrule(lr){4-6}\cmidrule(lr){7-9}\cmidrule(lr){10-12}\cmidrule(l){15-17}
\textbf{Dataset} & \textbf{Rel.} & \multicolumn{1}{c}{} & All & $O$ & $B$ & All & $O$ & $B$ & All & $O$ & $B$ & \multicolumn{1}{c}{} & \multicolumn{1}{c}{} & $O$--$B$ & $O$--$O$ & $B$--$B$ \\
\midrule
\multicolumn{17}{@{}l}{\textbf{Qwen3-VL-8B} --- \textit{vision encoder}} \\
CLEVR-Spatial & L--R & 99.1 & \cellcolor{dropbase!35.6!white}\textbf{54.6} & \cellcolor{dropbase!9.4!white}87.4 & \cellcolor{dropbase!4.2!white}93.7 & \cellcolor{dropbase!67.9!white}\textbf{14.2} & \cellcolor{dropbase!42.7!white}\textbf{45.7} & \cellcolor{dropbase!4.9!white}93.0 & \cellcolor{dropbase!5.4!white}92.2 & \cellcolor{dropbase!4.2!white}93.7 & \cellcolor{dropbase!1.4!white}97.3 & 99.2 & 50.0 & \cellcolor{dropbase!4.7!white}93.3 & 98.4 & \cellcolor{dropbase!8.7!white}88.3 \\
 & F--B & 99.7 & \cellcolor{dropbase!38.6!white}\textbf{51.5} & \cellcolor{dropbase!6.4!white}91.8 & \cellcolor{dropbase!1.3!white}98.1 & \cellcolor{dropbase!1.9!white}97.4 & 99.3 & 99.6 & \cellcolor{dropbase!56.6!white}\textbf{28.9} & \cellcolor{dropbase!49.8!white}\textbf{37.4} & 99.0 & 99.7 & 50.0 & \cellcolor{dropbase!1.6!white}97.7 & 99.5 & \cellcolor{dropbase!12.2!white}84.5 \\
What's Up & L--R & 99.1 & \cellcolor{dropbase!35.3!white}\textbf{55.0} & \cellcolor{dropbase!20.8!white}\textbf{73.0} & 98.5 & \cellcolor{dropbase!74.9!white}\textbf{5.5} & \cellcolor{dropbase!39.0!white}\textbf{50.4} & \cellcolor{dropbase!2.2!white}96.3 & \cellcolor{dropbase!7.1!white}90.1 & \cellcolor{dropbase!6.0!white}91.6 & \cellcolor{dropbase!0.8!white}98.0 & 99.8 & 50.1 & 100.0 & 100.0 & \cellcolor{dropbase!12.4!white}84.3 \\
 & F--B & 99.1 & \cellcolor{dropbase!35.4!white}\textbf{54.8} & \cellcolor{dropbase!21.4!white}\textbf{72.4} & \cellcolor{dropbase!14.7!white}80.7 & \cellcolor{dropbase!7.0!white}90.3 & \cellcolor{dropbase!3.5!white}94.7 & 99.6 & \cellcolor{dropbase!33.4!white}\textbf{57.5} & \cellcolor{dropbase!46.6!white}\textbf{40.8} & \cellcolor{dropbase!13.4!white}82.5 & 99.5 & 51.4 & 98.6 & 99.5 & \cellcolor{dropbase!26.5!white}\textbf{66.4} \\
 & O--U & 98.4 & \cellcolor{dropbase!31.8!white}\textbf{58.6} & \cellcolor{dropbase!23.8!white}\textbf{68.7} & \cellcolor{dropbase!2.8!white}94.9 & \cellcolor{dropbase!4.7!white}92.4 & \cellcolor{dropbase!3.4!white}94.0 & \cellcolor{dropbase!2.6!white}95.1 & \cellcolor{dropbase!36.7!white}\textbf{52.4} & \cellcolor{dropbase!38.2!white}\textbf{50.5} & \cellcolor{dropbase!7.4!white}89.2 & 100.0 & 64.4 & 100.0 & \cellcolor{dropbase!11.5!white}85.6 & \cellcolor{dropbase!2.7!white}96.6 \\
\midrule
\multicolumn{17}{@{}l}{\textbf{Qwen3-VL-8B} --- \textit{LLM}} \\
CLEVR-Spatial & L--R & 99.1 & \cellcolor{dropbase!5.9!white}91.7 & \cellcolor{dropbase!3.5!white}94.7 & \cellcolor{dropbase!3.3!white}95.0 & \cellcolor{dropbase!1.5!white}97.1 & \cellcolor{dropbase!24.5!white}\textbf{68.4} & \cellcolor{dropbase!5.8!white}91.8 & 99.0 & 99.1 & 99.0 & 99.2 & 50.0 & 98.5 & 98.8 & \cellcolor{dropbase!4.9!white}93.1 \\
 & F--B & 99.7 & 99.7 & 100.0 & 99.7 & 99.8 & 100.0 & 99.9 & 99.5 & 99.6 & 99.7 & 99.7 & 50.0 & 99.7 & 99.6 & \cellcolor{dropbase!1.1!white}98.3 \\
What's Up & L--R & 99.1 & \cellcolor{dropbase!7.2!white}90.0 & \cellcolor{dropbase!12.0!white}84.0 & \cellcolor{dropbase!3.5!white}94.7 & 98.4 & \cellcolor{dropbase!35.1!white}\textbf{55.2} & \cellcolor{dropbase!14.4!white}81.0 & 99.1 & 99.2 & 99.1 & 99.8 & 50.1 & 99.8 & 99.8 & \cellcolor{dropbase!39.4!white}\textbf{50.6} \\
 & F--B & 99.1 & 98.7 & 99.1 & 99.1 & 99.1 & 99.1 & 99.1 & 99.1 & 99.1 & 99.1 & 99.5 & 51.4 & 99.5 & 99.5 & \cellcolor{dropbase!61.7!white}\textbf{22.4} \\
 & O--U & 98.4 & \cellcolor{dropbase!1.5!white}96.5 & 98.1 & \cellcolor{dropbase!1.0!white}97.0 & 98.1 & 97.6 & 98.1 & \cellcolor{dropbase!1.3!white}96.8 & \cellcolor{dropbase!2.4!white}95.4 & \cellcolor{dropbase!0.9!white}97.3 & 100.0 & 64.4 & 100.0 & 100.0 & \cellcolor{dropbase!30.2!white}\textbf{62.3} \\
\midrule
\multicolumn{17}{@{}l}{\textbf{InternVL3-8B} --- \textit{vision encoder}} \\
CLEVR-Spatial & L--R & 99.8 & \cellcolor{dropbase!32.5!white}\textbf{59.1} & \cellcolor{dropbase!13.3!white}83.1 & \cellcolor{dropbase!1.6!white}97.7 & \cellcolor{dropbase!76.8!white}\textbf{3.8} & \cellcolor{dropbase!65.4!white}\textbf{18.0} & 98.8 & \cellcolor{dropbase!7.2!white}90.8 & \cellcolor{dropbase!3.0!white}95.9 & \cellcolor{dropbase!1.8!white}97.6 & 99.8 & 50.0 & \cellcolor{dropbase!2.5!white}96.6 & 99.2 & \cellcolor{dropbase!40.1!white}\textbf{49.7} \\
 & F--B & 99.6 & \cellcolor{dropbase!28.0!white}\textbf{64.5} & \cellcolor{dropbase!5.4!white}92.8 & 99.3 & 98.7 & 99.0 & 99.5 & \cellcolor{dropbase!46.2!white}\textbf{41.8} & \cellcolor{dropbase!15.2!white}80.5 & \cellcolor{dropbase!0.9!white}98.4 & 99.6 & 50.0 & \cellcolor{dropbase!0.9!white}98.5 & \cellcolor{dropbase!0.8!white}98.6 & \cellcolor{dropbase!39.4!white}\textbf{50.3} \\
What's Up & L--R & 97.1 & \cellcolor{dropbase!36.0!white}\textbf{52.1} & \cellcolor{dropbase!32.3!white}\textbf{56.7} & 96.2 & \cellcolor{dropbase!70.3!white}\textbf{9.1} & \cellcolor{dropbase!66.0!white}\textbf{14.6} & 97.1 & \cellcolor{dropbase!11.7!white}82.5 & \cellcolor{dropbase!9.7!white}84.9 & 97.6 & 99.8 & 50.1 & \cellcolor{dropbase!6.7!white}91.4 & 99.8 & \cellcolor{dropbase!39.9!white}\textbf{49.9} \\
 & F--B & 99.1 & \cellcolor{dropbase!35.4!white}\textbf{54.8} & \cellcolor{dropbase!29.5!white}\textbf{62.3} & \cellcolor{dropbase!7.7!white}89.5 & \cellcolor{dropbase!4.9!white}93.0 & \cellcolor{dropbase!5.3!white}92.5 & 99.1 & \cellcolor{dropbase!41.8!white}\textbf{46.9} & \cellcolor{dropbase!53.7!white}\textbf{32.0} & \cellcolor{dropbase!2.5!white}96.1 & 99.5 & 51.4 & \cellcolor{dropbase!3.7!white}94.9 & 99.1 & \cellcolor{dropbase!41.1!white}\textbf{48.1} \\
 & O--U & 92.2 & \cellcolor{dropbase!17.5!white}\textbf{70.3} & \cellcolor{dropbase!19.7!white}\textbf{67.6} & 93.2 & \cellcolor{dropbase!2.2!white}89.5 & \cellcolor{dropbase!1.9!white}89.7 & \cellcolor{dropbase!3.0!white}88.4 & \cellcolor{dropbase!35.5!white}\textbf{47.8} & \cellcolor{dropbase!39.8!white}\textbf{42.4} & 91.6 & 100.0 & 64.4 & \cellcolor{dropbase!1.1!white}98.6 & \cellcolor{dropbase!19.2!white}\textbf{76.0} & \cellcolor{dropbase!51.0!white}\textbf{36.3} \\
\midrule
\multicolumn{17}{@{}l}{\textbf{InternVL3-8B} --- \textit{LLM}} \\
CLEVR-Spatial & L--R & 99.8 & 99.2 & 99.0 & 99.2 & 99.5 & 99.7 & 99.6 & 99.7 & 99.7 & 99.6 & 99.8 & 50.0 & 99.0 & 99.7 & \cellcolor{dropbase!8.1!white}89.6 \\
 & F--B & 99.6 & 99.5 & 98.8 & 99.5 & 99.5 & 99.6 & 99.6 & 99.5 & 99.5 & 99.5 & 99.6 & 50.0 & 99.4 & 99.6 & \cellcolor{dropbase!1.7!white}97.5 \\
What's Up & L--R & 97.1 & 97.7 & 96.6 & 97.1 & 97.2 & 96.9 & 97.2 & 96.6 & 96.8 & 96.6 & 99.8 & 50.1 & 99.8 & 99.8 & \cellcolor{dropbase!3.7!white}95.1 \\
 & F--B & 99.1 & 99.6 & 99.1 & 99.1 & 99.1 & 99.1 & 99.1 & 99.1 & 99.1 & 99.1 & 99.5 & 51.4 & 99.5 & 99.5 & 98.6 \\
 & O--U & 92.2 & \cellcolor{dropbase!2.2!white}89.5 & \cellcolor{dropbase!1.1!white}90.8 & 91.6 & 91.4 & 92.7 & 91.4 & \cellcolor{dropbase!2.2!white}89.5 & \cellcolor{dropbase!1.5!white}90.3 & \cellcolor{dropbase!1.3!white}90.5 & 100.0 & 64.4 & 100.0 & 100.0 & \cellcolor{dropbase!3.3!white}95.9 \\
\midrule
\multicolumn{17}{@{}l}{\textbf{Gemma 4 E4B IT} --- \textit{vision encoder}} \\
CLEVR-Spatial & L--R & 77.8 & \cellcolor{dropbase!22.2!white}\textbf{50.0} & \cellcolor{dropbase!21.9!white}\textbf{50.3} & \cellcolor{dropbase!3.5!white}73.4 & \cellcolor{dropbase!39.0!white}\textbf{29.0} & \cellcolor{dropbase!26.2!white}\textbf{45.0} & \cellcolor{dropbase!1.4!white}76.0 & \cellcolor{dropbase!5.6!white}70.8 & \cellcolor{dropbase!11.9!white}62.9 & 77.9 & 77.8 & 50.0 & \cellcolor{dropbase!6.1!white}70.1 & 78.4 & \cellcolor{dropbase!7.0!white}69.0 \\
 & F--B & 70.7 & \cellcolor{dropbase!16.7!white}\textbf{49.8} & \cellcolor{dropbase!15.9!white}50.8 & \cellcolor{dropbase!8.6!white}60.1 & \cellcolor{dropbase!7.0!white}62.0 & \cellcolor{dropbase!11.3!white}56.6 & 71.4 & \cellcolor{dropbase!16.6!white}\textbf{50.0} & \cellcolor{dropbase!14.7!white}52.4 & \cellcolor{dropbase!6.6!white}62.5 & 70.7 & 50.0 & \cellcolor{dropbase!8.0!white}60.7 & \cellcolor{dropbase!2.8!white}67.2 & \cellcolor{dropbase!13.2!white}54.3 \\
What's Up & L--R & 93.6 & \cellcolor{dropbase!55.7!white}\textbf{24.0} & \cellcolor{dropbase!53.5!white}\textbf{26.8} & \cellcolor{dropbase!3.3!white}89.5 & \cellcolor{dropbase!63.9!white}\textbf{13.8} & \cellcolor{dropbase!54.2!white}\textbf{25.8} & 93.1 & \cellcolor{dropbase!18.5!white}\textbf{70.5} & \cellcolor{dropbase!19.5!white}\textbf{69.3} & 93.0 & 99.8 & 50.1 & \cellcolor{dropbase!1.6!white}97.8 & 99.8 & \cellcolor{dropbase!8.8!white}88.7 \\
 & F--B & 90.8 & \cellcolor{dropbase!44.2!white}\textbf{35.5} & \cellcolor{dropbase!59.6!white}\textbf{16.2} & \cellcolor{dropbase!27.0!white}\textbf{57.0} & \cellcolor{dropbase!23.5!white}\textbf{61.4} & \cellcolor{dropbase!22.1!white}\textbf{63.2} & \cellcolor{dropbase!1.1!white}89.5 & \cellcolor{dropbase!28.8!white}\textbf{54.8} & \cellcolor{dropbase!33.3!white}\textbf{49.1} & \cellcolor{dropbase!28.4!white}\textbf{55.3} & 90.7 & 51.4 & \cellcolor{dropbase!10.1!white}78.0 & 91.1 & \cellcolor{dropbase!28.8!white}\textbf{54.7} \\
 & O--U & 85.4 & \cellcolor{dropbase!40.9!white}\textbf{34.3} & \cellcolor{dropbase!54.7!white}\textbf{17.0} & 95.4 & \cellcolor{dropbase!6.1!white}77.8 & \cellcolor{dropbase!9.3!white}73.8 & 87.0 & \cellcolor{dropbase!26.2!white}\textbf{52.7} & \cellcolor{dropbase!27.7!white}\textbf{50.8} & \cellcolor{dropbase!18.6!white}\textbf{62.2} & 100.0 & 64.4 & \cellcolor{dropbase!9.9!white}87.7 & \cellcolor{dropbase!8.2!white}89.7 & \cellcolor{dropbase!9.3!white}88.4 \\
\midrule
\multicolumn{17}{@{}l}{\textbf{Gemma 4 E4B IT} --- \textit{LLM}} \\
CLEVR-Spatial & L--R & 77.8 & 78.9 & 78.2 & \cellcolor{dropbase!0.9!white}76.7 & \cellcolor{dropbase!2.4!white}74.8 & \cellcolor{dropbase!3.0!white}73.9 & 77.3 & 78.7 & 79.5 & 79.0 & 77.8 & 50.0 & 77.3 & \cellcolor{dropbase!1.5!white}75.9 & \cellcolor{dropbase!4.9!white}71.7 \\
 & F--B & 70.7 & \cellcolor{dropbase!7.1!white}61.9 & \cellcolor{dropbase!6.1!white}63.1 & \cellcolor{dropbase!2.9!white}67.1 & 69.9 & \cellcolor{dropbase!1.0!white}69.5 & 71.2 & \cellcolor{dropbase!2.8!white}67.2 & \cellcolor{dropbase!5.3!white}64.1 & \cellcolor{dropbase!3.4!white}66.5 & 70.7 & 50.0 & \cellcolor{dropbase!2.3!white}67.8 & \cellcolor{dropbase!1.0!white}69.5 & \cellcolor{dropbase!11.4!white}56.5 \\
What's Up & L--R & 93.6 & \cellcolor{dropbase!4.2!white}88.4 & 93.5 & \cellcolor{dropbase!1.2!white}92.1 & 93.8 & 93.6 & 93.6 & \cellcolor{dropbase!0.8!white}92.6 & 94.0 & 92.9 & 99.8 & 50.1 & 100.0 & 99.8 & \cellcolor{dropbase!12.0!white}84.8 \\
 & F--B & 90.8 & \cellcolor{dropbase!30.2!white}\textbf{53.1} & \cellcolor{dropbase!4.9!white}84.7 & \cellcolor{dropbase!27.7!white}\textbf{56.1} & \cellcolor{dropbase!3.5!white}86.4 & 89.9 & \cellcolor{dropbase!2.5!white}87.7 & \cellcolor{dropbase!23.9!white}\textbf{61.0} & 90.4 & \cellcolor{dropbase!20.4!white}\textbf{65.4} & 90.7 & 51.4 & 90.2 & 91.1 & \cellcolor{dropbase!63.2!white}\textbf{11.7} \\
 & O--U & 85.4 & \cellcolor{dropbase!4.1!white}80.3 & 87.8 & \cellcolor{dropbase!1.1!white}84.1 & 84.9 & 85.1 & 84.9 & 89.2 & 87.6 & 89.2 & 100.0 & 64.4 & \cellcolor{dropbase!1.1!white}98.6 & 100.0 & \cellcolor{dropbase!49.9!white}\textbf{37.7} \\
\bottomrule
\end{tabular}

\end{table*}

\subsection{Positional-encoding and attention-flow knockouts results of Qwen3-VL-8B, InternVL3-8B and Gemma 4 E4B IT}
\label{app:pe_attn_full}

Tab.~\ref{tab:ve_llm_interventions_3vlms} provides the per-relation accuracies for Qwen3-VL-8B, InternVL3-8B, and Gemma~4~E4B~IT on CLEVR-Spatial and What's Up. Background tokens refer to visual tokens corresponding to image regions that contain no objects.
Each intervention is applied separately in the vision encoder (VE) or the LLM.
Part~(a) removes positional encodings or reflects coordinates along the X or Y axis for all visual tokens (All), the two targets ($O$), or the background ($B$), while preserving patch content and token order.
Part~(b) blocks attention between targets and background ($O$--$B$), between the two targets ($O$--$O$), or among background tokens ($B$--$B$). These results show that the VE relies on both target positional encodings and background interactions, whereas the effects of LLM-side interventions vary by model and spatial relation.

\paragraph{Positional encoding.}
Spatial reasoning is most sensitive to positional encodings in the VE.
Removing them from all visual tokens substantially degrades every model-relation pair, while reflection along the relation-relevant axis reduces accuracy to near or below chance.
Orthogonal-axis reflections have much smaller effects.

Across every model--relation pair, perturbing target positions is more damaging than perturbing background positions under both removal and relation-relevant reflection.
Target-only reflections reduce accuracy to near or below chance in almost every case, except InternVL3 on CLEVR-Spatial F--B.
Background-only reflections cause relatively small accuracy drops in Qwen3-VL and InternVL3. For Gemma~4, however, both background-only and orthogonal-axis reflections substantially reduce accuracy on What's Up F--B.

Positional interventions in the LLM cause smaller accuracy drops. InternVL3 shows little change across these interventions. Qwen3-VL is largely unaffected when all visual positions are perturbed together, but its L--R accuracy drops when
only target or background positions are reflected, suggesting that their positional alignment matters. For Gemma~4, removing positional encodings from all visual tokens substantially reduces accuracy
on What's Up F--B.

\paragraph{Attention flow.}
Background interactions matter more than direct attention between the queried objects.
Blocking $O$--$O$ attention barely affects L--R and F--B in either module, with larger VE-side drops on What's Up O--U.
Blocking $O$--$B$ attention has limited effects, especially in the LLM.
By contrast, $B$--$B$ knockout causes the strongest VE-side degradation, reducing InternVL3 to near or below chance across all relations and substantially reducing accuracy in Qwen3-VL and Gemma~4, particularly on What's Up F--B.
LLM-side $B$--$B$ knockout has smaller effects on CLEVR-Spatial and InternVL3's What's Up results, but sharply degrades Qwen3-VL across all What's Up relations and Gemma~4 on F--B and O--U, sometimes to well below chance.

\subsection{Positional Encodings and Attention Flow Across Datasets}
\label{app:finding1-cross-dataset}

To assess whether the vision-encoder results on positional encodings and attention flow extend across visual distributions and question formats, we evaluate positional-encoding perturbations and attention-flow knockout on SpinBench-ORG and What's Up-COCO using Qwen2.5-VL-3B-Instruct.

\paragraph{Positional-encoding perturbations.}
Across all four spatial-relation subsets,
Table~\ref{tab:cross-dataset-pe} shows that each PE perturbation
causes a larger accuracy drop in the vision encoder (VE)
than in the LLM.
This consistent asymmetry supports the role of position-aware
visual encoding in spatial relation grounding across datasets.

\begin{table}[!htb]
\centering
\caption{
Accuracy (\%) under positional-encoding perturbations
for Qwen2.5-VL-3B-Instruct on SpinBench-ORG and What's Up-COCO.
LR, FN, and AB denote Left--Right, Far--Near, and Above--Below,
respectively.
}
\label{tab:cross-dataset-pe}
\small
\setlength{\tabcolsep}{2pt}
\renewcommand{\arraystretch}{1.08}
\begin{tabular}{llrrrr}
\toprule
& & \multicolumn{2}{c}{SpinBench-ORG}
    & \multicolumn{2}{c}{What's Up-COCO} \\
\cmidrule(lr){3-4}\cmidrule(lr){5-6}
Module & PE perturbation & LR & FN & LR & AB \\
\midrule
Full VLM & None       & 100.00 & 100.00 & 100.00 & 100.00 \\
\midrule
VE  & Remove          & 61.97 & 62.60 & 63.14 &  5.17 \\
VE  & Shuffle XY      & 65.73 & 51.91 & 62.29 & 25.86 \\
VE  & Shuffle X       & 63.38 & 62.60 & 62.71 & 63.79 \\
VE  & Shuffle Y       & 74.65 & 55.73 & 69.92 & 32.76 \\
\midrule
LLM & Remove          & 99.06 & 96.95 & 100.00 & 91.38 \\
LLM & Shuffle XY      & 99.53 & 96.95 &  98.73 & 87.93 \\
LLM & Shuffle X       & 99.06 & 96.95 &  98.73 & 100.00 \\
LLM & Shuffle Y       & 99.06 & 96.95 &  99.58 & 94.83 \\
\bottomrule
\end{tabular}
\end{table}

\begin{table}[!t]
\centering
\caption{
Accuracy (\%) under attention-flow knockout for
Qwen2.5-VL-3B-Instruct on SpinBench-ORG and What's Up-COCO.
Rows specify the attention flow removed in the vision encoder
(VE) or LLM.
$O_1$ and $O_2$ denote the queried objects, and $B$ denotes
background tokens.
}
\label{tab:cross-dataset-flow}
\small
\setlength{\tabcolsep}{4pt}
\renewcommand{\arraystretch}{1.08}
\begin{tabular}{lcrr}
\toprule
Module & Removed flow
& \shortstack{SpinBench\\ORG}
& \shortstack{What's Up\\COCO} \\
\midrule
Baseline & -- & 100.00 & 100.00 \\
\midrule
\multirow{3}{*}{VE}
& $O_1\leftrightarrow O_2$       & 97.37 & 98.97 \\
& $\{O_1,O_2\}\leftrightarrow B$ & 88.30 & 92.10 \\
& $B\leftrightarrow B$           & 63.16 & 57.04 \\
\midrule
\multirow{3}{*}{LLM}
& $O_1\leftrightarrow O_2$       & 97.37 & 97.23 \\
& $\{O_1,O_2\}\leftrightarrow B$ & 97.08 & 93.13 \\
& $B\leftrightarrow B$           & 91.23 & 71.48 \\
\bottomrule
\end{tabular}
\end{table}

\paragraph{Attention-flow knockout.}
Table~\ref{tab:cross-dataset-flow} reveals a consistent effects of attention-flow knockout on both datasets:
background--background removal produces the largest accuracy drop,
followed by object--background removal, while direct
object--object removal has the smallest effect.
Background--background knockout also reduces accuracy in the LLM,
particularly on What's Up-COCO, but less severely than in the VE.
These results show that background-token interactions are important in both the VE and the LLM.

\subsection{Influence of token order}

\begin{table}[!htb]
\centering
\caption{Image token order perturbation results of Qwen2.5-VL-3B on the CLEVR-Spatial dataset.
Token order is perturbed at the vision-encoder (VE) input or at the LLM input.}
\label{tab:input_shuffle}
\small
\setlength{\tabcolsep}{3.75pt}
\begin{tabular}{llrrrr}
\toprule
\multirow{2}{*}{Module} & \multirow{2}{*}{Mode} &
\multicolumn{2}{c}{Left-Right} &
\multicolumn{2}{c}{Front-Behind} \\
\cmidrule(lr){3-4}\cmidrule(lr){5-6}
& & Accuracy & Score & Accuracy & Score \\
\midrule
\multicolumn{2}{l}{VLM} & 100.00 & 98.10 & 100.00 & 99.01 \\
\midrule
\multirow{3}{*}{VE Input}
& Shuffle XY & 52.93 & 45.59 & 48.37 & 43.02 \\
& Shuffle X  & 62.87 & 58.09 & 90.76 & 68.92 \\
& Shuffle Y  & 34.24 & 37.45 & 8.61 & 27.51 \\
\midrule
\multirow{3}{*}{LLM Input}
& Shuffle XY & 99.92 & 96.43 & 95.65 & 91.29 \\
& Shuffle X  & 99.92 & 97.87 & 100.00 & 98.90 \\
& Shuffle Y  & 99.49 & 95.46 & 95.02 & 87.15 \\
\bottomrule
\end{tabular}
\end{table}

We apply \textit{token order perturbations} at multiple points along the visual pipeline, including the LLM input (image tokens) and the Vision Encoder input. 
We consider structured perturbations that progressively destroy 2D geometry, such as global shuffling and directional reversals.
The results are shown in Table~\ref{tab:input_shuffle}. When token order perturbations are applied at the LLM input stage, model performance remains nearly unchanged, even under severe disruptions such as global shuffling, directional reversal, and additional embedding noise. 
The LLM is largely insensitive to the ordering of image tokens. 
In contrast, applying the same perturbations at the Vision Encoder input leads to a dramatic performance collapse. 
VE-input perturbations cause larger and more variable accuracy drops than LLM-input perturbations. This pattern is consistent with spatial information being encoded during visual processing and remaining usable after subsequent reordering of the encoded visual tokens.
These results reveal a clear structural dependency: spatial information is tightly coupled to the geometry of visual representations, but largely decoupled from token ordering at the LLM stage. Our results suggest that the Vision Encoder constructs a geometry-aware embedding space in which spatial relations are already encoded, while the LLM reads out these representations with little reliance on image-token order.

\section{Additional Results of Sec.~\ref{sec:llmsearchheads}: Specialized Spatial Heads in the LLM}
\label{app:addfinding2_results}

\subsection{Details of the Head-Choice Comparison}
\label{app:head_choice}

\paragraph{Setup.}
We use Qwen3-VL-8B-Instruct and select native KV groups as the unit (36 layers $\times$ 8 groups $=$ 288 groups, each shared by 4 query heads).
We evaluate on the full What's Up (4{,}958 questions) and SpinBench (2{,}599 questions) sets and strict first-answer-token scoring.
Each head list is fixed once selected on Clevr-Spatial dataset and shared across benchmarks and token budgets.

\paragraph{Baselines.}
All baselines are scored on the same 911 CLEVR-Spatial calibration samples.
The scored visual source $\mathcal V(x)$ is all image tokens in comparison~(a) and the background tokens in comparison~(b).
\begin{itemize}[leftmargin=1.2em, itemsep=0pt, topsep=2pt]
\item \textbf{Random} samples groups without replacement from all 288 groups with seeds 17, 43, and 101.
\item \textbf{Attention mass} scores layer $l$, group $g$ by the unnormalized softmax attention from the last prompt position $q_{\mathrm{last}}$ to $\mathcal V(x)$ in an unrestricted calibration pass:
\begin{equation}
\mathrm{score}_{l,g}=\frac{1}{|\mathcal C|}\sum_{x\in\mathcal C}\frac{1}{|Q(g)|}\sum_{h\in Q(g)}\sum_{j\in\mathcal V(x)}A_{l,h}(q_{\mathrm{last}},j),
\end{equation}
where $\mathcal C$ is the calibration set and $Q(g)$ the query heads of group $g$.
Within each layer, it selects the top-$k_l$ groups, where $k_l$ equals our per-layer count in~(b) and is scaled proportionally from it in~(a).
\item \textbf{Localization heads} follow~\citet{kang2025your}: candidates are first filtered by mean visual attention mass; for each sample, each candidate's attention map on the 2D token grid is thresholded at its mean, and compute the entropy of the areas of its 8-connected components. We select the 10 lowest-entropy candidates for each sample, then retain the groups selected most frequently across samples.
\end{itemize}

\paragraph{Comparison (a): matched visual KV budget.}
Our method retains all visual tokens in the 35 background groups identified on CLEVR-Spatial and only $\mathcal F$ ($K{=}8$) in the remaining 253 groups.
Each baseline retains all visual tokens in its selected groups and no visual tokens in the others.
Selecting 40 groups on What's Up and 43 on SpinBench matches our total number of retained visual KV entries across each test set.

\paragraph{Comparison (b): matched background heads.}
Every method gives all visual tokens to 35 groups and the same $\mathcal F$ to the remaining 253 groups, with $K{=}64$.

\paragraph{Metrics.}
We report accuracy, the drop relative to the unrestricted model in percentage points, and the visual KV retention ratio, \ie the total number of accessible visual KV entries over the test set divided by that of the unrestricted model.
For Random, we report per-seed results and the mean\,$\pm$\,sample standard deviation.

\subsection{Source-Specific Heads Across VLMs}

We extend the analysis to Qwen2.5-VL-3B and Qwen3-VL-4B on CLEVR-Spatial (Table~\ref{tab:cross_model_source_heads}).
Across all evaluated settings, independently learned background
and target head sets achieve higher accuracy with access to
their matched visual source than to the mismatched source,
while remaining close to or matching full-model accuracy.

\begin{table}[!htbp]
\centering
\caption{
Source-specific head analysis across VLMs on CLEVR-Spatial.
Accuracy is reported in percent. L--R: Left--Right; F--B: Front--Behind.
The full-model accuracy is 100.00 for Qwen2.5-VL-3B on both tasks and 98.32 for Qwen3-VL-4B.
The specificity gap is the accuracy under the matched visual
source minus that under the mismatched source.
}
\label{tab:cross_model_source_heads}
\footnotesize
\setlength{\tabcolsep}{4pt}
\begin{tabular}{@{}lllcccc@{}}
\toprule
\multirow{2}{*}{Model} & \multirow{2}{*}{Task} & \multirow{2}{*}{Heads}
& \multicolumn{2}{c}{Source-Only} & \multirow{2}{*}{Gap} & \multirow{2}{*}{\#Heads (\%)} \\
\cmidrule(lr){4-5}
& & & Bg. & Tgt. & & \\
\midrule
\multirow{4}{*}{\shortstack[l]{Qwen2.5-\\VL-3B}} & \multirow{2}{*}{L--R}
  & Background & \textbf{100.00} & 80.67 & 19.33 & 10 (1.74\%) \\
& & Target & 88.24 & \textbf{98.32} & 10.08 & 38 (6.60) \\
\cmidrule(lr){2-7}
& \multirow{2}{*}{F--B}
  & Background & \textbf{100.00} & 81.08 & 18.92 & 11 (1.91) \\
& & Target & 82.88 & \textbf{100.00} & 17.12 & 24 (4.17) \\
\midrule
\multirow{2}{*}{\shortstack[l]{Qwen3-\\VL-4B}} & \multirow{2}{*}{L--R}
  & Background & \textbf{100.00} & 84.03 & 15.97 & 41 (14.24) \\
& & Target & 94.96 & \textbf{97.48} & 2.52 & 46 (15.97) \\
\bottomrule
\end{tabular}
\end{table}

\subsection{Source-Specific Heads Across Datasets}

Across all three datasets (Table~\ref{tab:cross_dataset_source_heads}), fewer than 3.5\% of attention heads
in Qwen2.5-VL-3B-Instruct recover most or all of the accuracy
achieved by the full model.
These selected heads consistently achieve higher accuracy
when accessing background tokens than when restricted to
target tokens, supporting their source-specific role
across datasets.

\begin{table}[!htbp]
\centering
\caption{
Source-specific head analysis of Qwen2.5-VL-3B-Instruct across CLEVR-Spatial, SpinBench-ORG, and What'sUp-COCO.
Accuracy is reported in percent. The full-model accuracy is 100.00 on CLEVR-Spatial, 88.37 on SpinBench-ORG, and 70.45 on What'sUp-COCO.
The specificity gap is the accuracy under the matched visual
source minus that under the mismatched source.
}
\label{tab:cross_dataset_source_heads}
\footnotesize
\setlength{\tabcolsep}{4pt}
\begin{tabular}{@{}llcccc@{}}
\toprule
\multirow{2}{*}{Dataset} & \multirow{2}{*}{Heads}
& \multicolumn{2}{c}{Source-Only} & \multirow{2}{*}{Gap} & \multirow{2}{*}{\#Heads (\%)} \\
\cmidrule(lr){3-4}
& & Bg. & Tgt. & & \\
\midrule
\multirow{2}{*}{CLEVR-Spatial} & Background
  & \textbf{100.00} & 80.67 & 19.33 & 10 (1.74) \\
& Target & 87.39 & \textbf{98.32} & 10.92 & 38 (6.60) \\
\midrule
\multirow{2}{*}{SpinBench-ORG} & Background
  & \textbf{86.05} & 65.12 & 20.93 & 9 (1.56) \\
& Target & 74.42 & \textbf{93.02} & 18.60 & 33 (5.73) \\
\midrule
\multirow{2}{*}{What'sUp-COCO} & Background
  & \textbf{72.73} & 50.00 & 22.73 & 20 (3.47) \\
& Target & 50.00 & \textbf{72.73} & 22.73 & 19 (3.30) \\
\bottomrule
\end{tabular}
\end{table}

\subsection{Additional Necessity-Based Spatial Head Analysis of Qwen and SpaceQwen}
\label{app:additional_head_results}

\begin{figure}[!t]
    \centering
    \includegraphics[width=\linewidth]{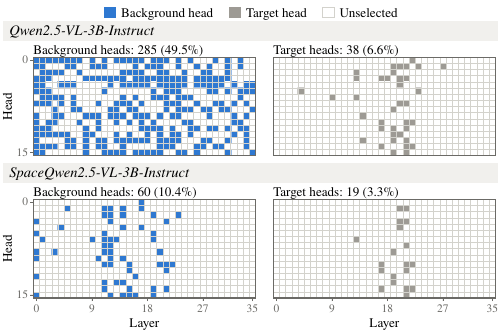}
    \caption{
    Necessity-based head identification results on the CLEVR-Spatial Left--Right task for Qwen2.5-VL-3B-Instruct (top) and SpaceQwen2.5-VL-3B-Instruct (bottom).
    Each grid spans 36 layers (x-axis) $\times$ 16 attention heads (y-axis); blue cells mark background heads and gray cells mark target-object heads.
    Background heads and target-object heads exhibit distinct spatial distributions across layers and attention heads.
    }
    \label{fig:appendix_necessity_heads}
\end{figure}

We also report the results obtained using the necessity loss in Equation~\ref{eq:necessity} on Qwen2.5-VL-3B-Instruct and SpaceQwen2.5-VL-3B-Instruct~\citep{jia2026omnispatial} under the CLEVR-Spatial Left-Right task (Figure \ref{fig:appendix_necessity_heads}).

\paragraph{Necessity Loss.}
To measure \emph{reliance} on background information, we evaluate the prediction drop after removing access to background tokens:
\begin{equation}
\mathcal{L}_{\mathrm{remove\text{-}bg}}
=
-
\mathbb{E}_{(x,y^*)\sim\mathcal D}
\left[
\log P(y^* \mid x)
-
\log P(y^* \mid x^{tg}_{\mathcal H})
\right].
\label{eq:necessity}
\end{equation}
where $x^{tg}_{\mathcal H}$ is the input after the heads in $\mathcal H$ lose access to background tokens.
A smaller (more negative) $\mathcal{L}_{\mathrm{remove\text{-}bg}}$ value indicates that the selected heads depend more strongly on background information, since masking their access causes a larger confidence reduction.

The two models exhibit markedly different reliance structures over background and target-object information.
In Qwen2.5-VL-3B-Instruct, we could not find a sparse background-necessity set.
Even after blocking background access for 285/576 heads (49.5\%), the model still maintains 100.0\% accuracy, although its prediction confidence drops substantially ($\Delta \log p = 11.34$).
By contrast, target-object information is concentrated in a much smaller and more necessary subset:
blocking target-object access for only 38/576 heads (6.6\%) reduces accuracy to 54.6\%.

SpaceQwen2.5-VL-3B-Instruct shows a qualitatively different pattern.
Both sources become supported by compact but accuracy-critical head subsets:
the background-necessity set contains only 60/576 heads (10.4\%), and the target-object set contains only 19/576 heads (3.3\%).
Removing the corresponding source access from either subset sharply degrades accuracy, to 57.1\% for background and 55.5\% for target objects.
This suggests that SpaceQwen reorganizes spatial reliance so that both background and target-object pathways become sparse and functionally necessary.
Together, these results indicate that SpaceQwen compresses spatial reasoning into smaller and more decisive head circuits, preserving the core target-object pathway while substantially reshaping background-dependent processing.

\subsection{Implementation Details of Spatial-Head-Guided Inference}
\label{app:mglp}

\paragraph{Configuration.}
We use the visual tokens $\mathcal{I}$, non-visual prompt tokens $\mathcal{P}$, and background head groups $\mathcal{H}_{\mathrm{bg}}$ identified on CLEVR-Spatial in Tab.~\ref{tab:spatial-heads}, Sec.~\ref{sec:llmsearchheads}.
Let $D,G$ denote the numbers of decoder layers and native KV groups per layer.
Both models process the full sequence through layer~20, using its value projections to select $\mathcal{F}$ once during prefill.
The budget $k=\min(K,|\mathcal{I}|)$ is shared across all input images.
Tab.~\ref{tab:mglp_configurations} lists the configurations. 
To ensure a fair comparison, all efficiency experiments are conducted using two NVIDIA H100 SXM5 GPUs (80 GB each).

\begin{table}[ht]
\centering
\small
\setlength{\tabcolsep}{3pt}
\caption{Inference configurations. Layers~0--20 process the full sequence in both models during prefill.}
\begin{tabular}{@{}lcc@{}}
\toprule
Setting & Qwen3-VL-8B & InternVL3-8B \\
\midrule
Decoder layers $D$ & 36 & 28 \\
KV groups/layer $G$ & 8 & 4 \\
Background groups $m$ & 35 & 16 \\
Visual budget $K$ & 40 & 8 \\
Compact layers & 21--35 & 21--24, 26 \\
Full layers after~20 & None & 25, 27 \\
\bottomrule
\end{tabular}
\label{tab:mglp_configurations}
\end{table}

\paragraph{Two-stage selection of the Shared foreground visual subset $\mathcal{F}$.}
Before answer generation, we identify the visual tokens to retain. The LLM then computes standard query-key attention over the tokens retained by each KV group.
Following~\citet{sun2026ivcprune}, let $v_{g,i}\in\mathbb{R}^{d_v}$ be the layer-20 value vector at position $i$ in native KV group $g$.
For any nonempty query set $\mathcal{U}$, define
\begin{equation}
\begin{aligned}
w_{g,q,j}
&=\frac{\exp(v_{g,q}^{\top}v_{g,j}/\sqrt{d_v})}
{\sum_{r\in\mathcal{I}}\exp(v_{g,q}^{\top}v_{g,r}/\sqrt{d_v})},\\
s_j(\mathcal{U})
&=\frac{1}{G|\mathcal{U}|}\sum_{g=1}^{G}\sum_{q\in\mathcal{U}}w_{g,q,j}.
\end{aligned}
\label{eq:selector_aggregate_scores}
\end{equation}
We select 1\% visual anchors and then score all image tokens with the concatenated prompt and anchor queries:
\begin{equation}
\begin{aligned}
n_a&=\min\!\left(|\mathcal{I}|,\max\!\left(1,\lceil0.01|\mathcal{I}|\rceil\right)\right),\\
\mathcal{A}&=\operatorname{TopK}(s(\mathcal{Q}),n_a),\\
f_j&=\frac{|\mathcal{Q}|\,s_j(\mathcal{Q})+n_a\,s_j(\mathcal{A})}
{|\mathcal{Q}|+n_a},\\
\mathcal{F}&=\operatorname{TopK}(f,k),
\end{aligned}
\label{eq:selector_final_subset}
\end{equation}
where $\operatorname{TopK}$ returns visual indices.
The anchor count $n_a$ is set independently of $K$.
The selected foreground indices are shared across layers and groups.
Note that the subset $\mathcal{F}$ is an estimate of foreground tokens and is not constrained to foreground regions.
Unlike IVC-Prune~\citep{sun2026ivcprune}, which explicitly retains IVC tokens selected using RoPE, we ranks visual tokens using value-vector similarities without explicitly scoring positional coordinates.
Background groups retain all visual tokens, while the remaining groups retain a shared subset $\mathcal{F}$ selected from all visual positions.

\paragraph{KV caching during prefill and decoding.}
Following Eq.~\ref{eq:visual_kv_retention}, background groups retain $\mathcal{P}\cup\mathcal{I}$, while the remaining groups retain $\mathcal{P}\cup\mathcal{F}$.
Query heads sharing a native KV group share its cache.

During prefill, all layers up to and including the selection layer process every visual and non-visual token.
After selection, MGLP processes only $\mathcal{P}\cup\mathcal{F}$ in layers without background groups.
Layers containing background groups continue to process all tokens; in these layers, non-background heads can attend to visual tokens outside $\mathcal{F}$, subject to the causal mask.
However, non-background groups save only the KV entries for $\mathcal{P}\cup\mathcal{F}$ for subsequent decoding.

During decoding, query heads in background groups use the KV entries of all visual prompt tokens, while those in the remaining groups use only the visual KV entries in $\mathcal{F}$.
All query heads also use the KV entries of all non-visual prompt tokens and generated text tokens processed so far.
As each generated token is processed, its keys and values are computed for each KV group and appended to that group's cache for use in subsequent decoding steps.

\paragraph{Mask-guided prefill (MGLP).}
MGLP uses the fixed background-group mask to determine which layers can skip unselected visual tokens.
Let $M_{\ell,g}=1$ if KV group $g$ in layer $\ell$ belongs to $\mathcal{H}_{\mathrm{bg}}$, and $0$ otherwise.
The positions processed by layer $\ell$ are
\begin{equation}
\mathcal{J}_{\ell}=
\begin{cases}
\mathcal{P}\cup\mathcal{F},
& \ell>20 \text{ and layer $\ell$ has no background group},\\
\mathcal{P}\cup\mathcal{I},&\text{otherwise}.
\end{cases}
\label{eq:mglp_active_positions}
\end{equation}
After token selection, MGLP processes only
$\mathcal{P}\cup\mathcal{F}$ in layers without background groups,
where every KV group retains only these positions.
Layers containing background groups continue to process all visual and non-visual tokens.
When only $\mathcal{P}\cup\mathcal{F}$ is processed,
normalization, Q/K/V projections, attention, output projection,
and the FFN operate only on these retained positions.
Visual tokens outside $\mathcal{F}$ contribute neither queries nor keys/values in that layer, and their residual states remain unchanged.
Token order and native position IDs are preserved, and
attention remains causal.

When consecutive layers process only $\mathcal{P}\cup\mathcal{F}$,
we pass the hidden states of these tokens from one layer to the next.
The hidden states of all other visual tokens remain unchanged.
For tokens in $\mathcal{P}\cup\mathcal{F}$, we use their latest hidden states. For the other visual tokens, we use their hidden states from before the skipped layers.
These visual tokens resume computation at this later layer,
without running through the layers they skipped.
The KV caches of earlier non-background groups still contain only entries for $\mathcal{P}\cup\mathcal{F}$.

\paragraph{Layer execution and position IDs.}

For Qwen3-VL-8B, layers 0--20 process all tokens.
After layer 20, we select the hidden states at
$\mathcal{P}\cup\mathcal{F}$ and pass only these states through
layers 21--35.
The final RMSNorm is also applied only to these retained states.
For InternVL3-8B, layers 0--20, 25, and 27 process all tokens,
whereas layers 21--24 and 26 process only
$\mathcal{P}\cup\mathcal{F}$.
Before layer 25, we combine the updated states of
$\mathcal{P}\cup\mathcal{F}$ with the saved states of the other
visual tokens, placing every token in its original sequence position.
The retained tokens therefore enter layer 25 with their
layer-24 output states, while the other visual tokens enter
with their unchanged layer-20 output states.
The same procedure applies before layer 27: tokens skipped
by layer 26 rejoin with their layer-25 output states.

Selecting tokens does not change their order or position IDs.
For Qwen3-VL, this includes preserving each token's original temporal, height, and width MRoPE coordinates.
During decoding, generated tokens receive the same position IDs they would receive with the original, unpruned prompt.

\paragraph{Average visual KV budget.}
Let $D$ be the number of LLM layers and $G$ the number of native KV groups per layer.
Across these $DG$ groups, the $m=|\mathcal{H}_{\mathrm{bg}}|$
background groups each retain all $V_x$ visual tokens of input $x$.
Each remaining group retains $\min(K,V_x)$ visual tokens.
The average number of retained visual tokens per KV group is therefore
\begin{equation}
\overline{V}_{\mathrm{KV}}(x)
=\frac{mV_x+(DG-m)\min(K,V_x)}{DG}.
\label{eq:effective_visual_kv_budget}
\end{equation}
The reported \emph{Tokens} metric averages this value across evaluation inputs.
Each native KV group is counted once, regardless of how many query heads share it.
For Qwen3-VL-8B with $K=40$ and $V_x=150$, 35 groups retain 150 visual tokens each, while the remaining 253 groups retain 40 each, giving an average of approximately 53.37.
This exceeds the 40 visual tokens processed by each compact prefill layer because the metric also counts the full visual caches retained by background groups.

\begin{table}[htbp]
\centering
\captionsetup{position=top}
\caption{\textbf{Sensitivity to the shared token budget $K$}
(Qwen3-VL-8B).
The head mask identified on CLEVR-Spatial is fixed.
KV reports retained visual KV entries as a percentage of those retained without pruning.}
\label{tab:budget}
\vspace{-1mm}
\tabcompact
\setlength{\tabcolsep}{7pt}
\renewcommand{\arraystretch}{1.16}
\begin{tabular}{@{}lcccc@{}}
\toprule
\multirow{2}{*}{\textbf{Budget}} & \multicolumn{2}{c}{\textbf{SpinBench}} & \multicolumn{2}{c}{\textbf{What's Up}} \\
\cmidrule(lr){2-3}\cmidrule(lr){4-5}
 & Acc.\ (\%)$\uparrow$ & KV (\%)$\downarrow$ & Acc.\ (\%)$\uparrow$ & KV (\%)$\downarrow$ \\
\midrule
$K{=}8$ & 68.06 & 14.95 & 74.47 & 13.90 \\
$K{=}16$ & 67.95 & 17.75 & 74.71 & 15.65 \\
$K{=}24$ & 68.37 & 20.55 & 74.61 & 17.40 \\
$K{=}32$ & 68.41 & 23.35 & 74.65 & 19.15 \\
$K{=}40$ & 68.80 & 26.15 & 74.73 & 20.90 \\
$K{=}48$ & 68.83 & 28.95 & 74.83 & 22.65 \\
$K{=}56$ & 68.72 & 31.75 & 74.93 & 24.40 \\
$K{=}64$ & 68.49 & 34.55 & 74.79 & 26.15 \\
$K{=}72$ & 68.68 & 36.35 & 74.75 & 27.89 \\
$K{=}80$ & 68.68 & 38.15 & 74.85 & 29.64 \\
\bottomrule
\end{tabular}
\vspace{-6pt}
\end{table}

\subsection{Sensitivity to the foreground token budget}
With the head mask fixed, $K$ controls the size of the shared visual subset $\mathcal{F}$ retained by non-background groups;
background groups retain all visual tokens at every budget.
We vary $K$ from 8 to 80 on SpinBench and What's Up, using the head mask identified on CLEVR-Spatial
(Tab.~\ref{tab:budget}).
Accuracy varies by less than one percentage point on either dataset, while the retained visual KV increases with $K$.
Larger budgets therefore increase cache storage without
consistently improving accuracy.
These results indicate that a small shared subset is sufficient on these two benchmarks.

\ifdefined\thetable
  \let\EndKVTablePreview\relax
\else
  \documentclass[10pt,letterpaper]{article}
  \usepackage[letterpaper,textwidth=6.875in,textheight=9in,centering]{geometry}
  \usepackage[T1]{fontenc}
  \usepackage{times,graphicx,booktabs}
  \usepackage[table]{xcolor}
  \usepackage[font=small,labelsep=period]{caption}
  \usepackage{subcaption}
  \pagestyle{empty}
  \begin{document}
  \setcounter{table}{9}
  \def\EndKVTablePreview{\end{document}}
\fi

\begin{table*}[!t]
\centering
\newcommand{\dup}[1]{{\color{green!45!black}\footnotesize(+#1)}}
\newcommand{\ddn}[1]{{\color{red!75!black}\footnotesize($-$#1)}}
\newcommand{\dz}{{\color{black!65}\footnotesize($\pm$0.0)}}
\newcommand{\tokf}[1]{{\color{black!65}\footnotesize(#1)}}
\setlength{\tabcolsep}{0.8pt}
\setlength{\abovecaptionskip}{3pt}
\setlength{\belowcaptionskip}{4pt}
\renewcommand{\arraystretch}{1.22}

\captionsetup{position=top,skip=7pt}
\captionsetup[subtable]{position=top,labelformat=simple,labelsep=space,
  font=small,labelfont=bf,textfont=bf,justification=centering,skip=4pt}
\renewcommand{\thesubtable}{(\alph{subtable})}
\caption[Accuracy and efficiency under visual KV compression across nine benchmarks]{%
  \textbf{Accuracy and efficiency under visual KV compression across nine benchmarks.}
  Acc.\ reports accuracy (\%) except for the MME total and POPE mean F1.
  Parentheses next to scores show changes from Full KV in points
  ({\color{green!45!black}green} for gains and {\color{red!75!black}red} for losses).
  The Tokens column gives the mean number of visual tokens retained per layer, with the percentage of Full KV in parentheses.
  E2E, prefill and decode times are in ms per sample. Thru.\ measures decode steps per second.
  \textbf{Bold} and \underline{underlining} mark the best and second-best distinct values for each model and benchmark.}
\label{tab:appendix_kv}
\begin{subtable}[t]{0.482\linewidth}
  \centering
  \caption{Qwen3-VL-8B}
  \label{tab:appendix_qwen}
  \resizebox{\linewidth}{!}{%
  \begin{tabular*}{33.5em}{@{\extracolsep{\fill}}lcccccc@{}}
    \toprule
    Method & Acc.$\uparrow$ & Tokens$\downarrow$ & E2E$\downarrow$ & Prefill$\downarrow$ & Decode$\downarrow$ & Thru.$\uparrow$ \\
    \midrule
    \multicolumn{7}{@{}l}{\textbf{General VQA}} \\
    \midrule\addlinespace[1pt]
    \rowcolor{gray!10}[0pt][0pt] \multicolumn{7}{@{}l}{MME {\color{gray}(perception + cognition)}} \\
    IVC-Prune & 2381.1 \ddn{10.1} & 878.1 \tokf{50.0} & \underline{299.5} & \underline{268.2} & 31.3 & 34.0 \\
    N\"uwa & 2371.8 \ddn{19.5} & \underline{844.7} \tokf{48.1} & 338.6 & 307.7 & 30.9 & 34.7 \\
    Ours (w/o MGLP) & \underline{2391.2} \dz & \textbf{526.7} \tokf{30.0} & 304.7 & 282.1 & \underline{22.6} & \underline{47.1} \\
    Ours (w/ MGLP) & \textbf{2393.0} \dup{1.8} & \textbf{526.7} \tokf{30.0} & \textbf{279.5} & \textbf{257.0} & \textbf{22.5} & \textbf{47.2} \\
    \midrule\addlinespace[1pt]
    \rowcolor{gray!10}[0pt][0pt] \multicolumn{7}{@{}l}{MMStar} \\
    IVC-Prune & \underline{63.9} \ddn{0.1} & 122.7 \tokf{50.0} & 105.4 & 63.7 & 41.7 & 33.6 \\
    N\"uwa & 61.4 \ddn{2.6} & \underline{118.0} \tokf{48.1} & 105.6 & \underline{63.2} & 42.4 & 34.4 \\
    Ours (w/o MGLP) & \textbf{64.0} \dz & \textbf{72.9} \tokf{29.7} & \underline{94.6} & 63.8 & \underline{30.8} & \underline{46.4} \\
    Ours (w/ MGLP) & \underline{63.9} \ddn{0.1} & \textbf{72.9} \tokf{29.7} & \textbf{92.8} & \textbf{62.8} & \textbf{30.0} & \textbf{46.6} \\
    \midrule\addlinespace[1pt]
    \rowcolor{gray!10}[0pt][0pt] \multicolumn{7}{@{}l}{GQA} \\
    IVC-Prune & \underline{61.5} \ddn{0.1} & 134.2 \tokf{50.0} & 95.1 & \underline{57.8} & 37.3 & 33.7 \\
    N\"uwa & 61.2 \ddn{0.4} & \underline{128.7} \tokf{48.0} & 93.7 & \textbf{57.2} & 36.5 & 34.3 \\
    Ours (w/o MGLP) & \textbf{61.6} \dz & \textbf{80.1} \tokf{29.8} & \underline{84.0} & \textbf{57.2} & \underline{26.8} & \textbf{46.9} \\
    Ours (w/ MGLP) & 61.1 \ddn{0.5} & \textbf{80.1} \tokf{29.8} & \textbf{83.8} & \textbf{57.2} & \textbf{26.6} & \underline{46.8} \\
    \midrule\addlinespace[1pt]
    \rowcolor{gray!10}[0pt][0pt] \multicolumn{7}{@{}l}{POPE {\color{gray}(mean F1 over random / popular / adversarial)}} \\
    IVC-Prune & \textbf{88.1} \dup{0.1} & 134.6 \tokf{50.0} & 87.0 & 57.4 & 29.6 & 33.7 \\
    N\"uwa & 87.9 \ddn{0.1} & \underline{129.2} \tokf{48.0} & 85.9 & \underline{56.8} & \underline{29.1} & 34.4 \\
    Ours (w/o MGLP) & \underline{88.0} \dz & \textbf{80.2} \tokf{29.8} & \underline{78.3} & 56.9 & \textbf{21.4} & \underline{46.7} \\
    Ours (w/ MGLP) & \textbf{88.1} \dup{0.2} & \textbf{80.2} \tokf{29.8} & \textbf{78.1} & \textbf{56.7} & \textbf{21.4} & \textbf{46.8} \\
    \midrule
    \multicolumn{7}{@{}l}{\textbf{Spatial reasoning}} \\
    \midrule\addlinespace[1pt]
    \rowcolor{gray!10}[0pt][0pt] \multicolumn{7}{@{}l}{CLEVR-Spatial} \\
    IVC-Prune & \textbf{99.6} \dz & 75.0 \tokf{50.0} & 100.4 & 56.7 & 43.7 & 34.3 \\
    N\"uwa & 99.3 \ddn{0.2} & \underline{71.9} \tokf{47.9} & 98.6 & \textbf{56.0} & 42.6 & 34.9 \\
    Ours (w/o MGLP) & \underline{99.5} \dz & \textbf{44.6} \tokf{29.7} & \underline{88.6} & 56.7 & \underline{32.0} & \underline{46.9} \\
    Ours (w/ MGLP) & \underline{99.5} \dz & \textbf{44.6} \tokf{29.7} & \textbf{88.2} & \underline{56.3} & \textbf{31.9} & \textbf{47.1} \\
    \midrule\addlinespace[1pt]
    \rowcolor{gray!10}[0pt][0pt] \multicolumn{7}{@{}l}{What's Up} \\
    IVC-Prune & \textbf{75.1} \dup{0.2} & 200.9 \tokf{50.0} & 96.2 & \underline{63.4} & 32.8 & 33.8 \\
    N\"uwa & 74.6 \ddn{0.2} & \underline{193.1} \tokf{48.1} & 94.2 & \textbf{62.2} & 32.0 & 34.6 \\
    Ours (w/o MGLP) & 74.9 \dz & \textbf{120.0} \tokf{29.9} & \underline{89.3} & 65.0 & \textbf{24.3} & \textbf{45.8} \\
    Ours (w/ MGLP) & \underline{75.0} \dup{0.1} & \textbf{120.0} \tokf{29.9} & \textbf{88.1} & 63.7 & \underline{24.4} & \underline{45.6} \\
    \midrule\addlinespace[1pt]
    \rowcolor{gray!10}[0pt][0pt] \multicolumn{7}{@{}l}{SpinBench} \\
    IVC-Prune & \textbf{69.0} \dup{0.1} & 125.5 \tokf{50.0} & 179.5 & 80.2 & 99.3 & 31.7 \\
    N\"uwa & 68.2 \ddn{0.7} & \underline{120.9} \tokf{48.2} & 254.0 & 133.8 & 120.2 & 30.3 \\
    Ours (w/o MGLP) & \underline{68.9} \dz & \textbf{75.3} \tokf{30.0} & \underline{126.8} & \underline{60.3} & \underline{66.5} & \underline{46.5} \\
    Ours (w/ MGLP) & 68.7 \ddn{0.2} & \textbf{75.3} \tokf{30.0} & \textbf{124.7} & \textbf{59.7} & \textbf{65.0} & \textbf{46.6} \\
    \midrule\addlinespace[1pt]
    \rowcolor{gray!10}[0pt][0pt] \multicolumn{7}{@{}l}{3DSRBench} \\
    IVC-Prune & \textbf{54.7} \dup{0.2} & 135.2 \tokf{50.0} & 115.9 & 57.7 & 58.1 & 33.7 \\
    N\"uwa & 54.1 \ddn{0.4} & \underline{129.7} \tokf{48.0} & 112.2 & \textbf{57.0} & 55.2 & \underline{34.6} \\
    Ours (w/o MGLP) & \underline{54.5} \dz & \textbf{80.3} \tokf{29.7} & \underline{98.5} & 57.2 & \underline{41.3} & \textbf{46.7} \\
    Ours (w/ MGLP) & \textbf{54.7} \dup{0.2} & \textbf{80.3} \tokf{29.7} & \textbf{98.0} & \underline{57.1} & \textbf{40.9} & \textbf{46.7} \\
    \midrule\addlinespace[1pt]
    \rowcolor{gray!10}[0pt][0pt] \multicolumn{7}{@{}l}{SpatialScore} \\
    IVC-Prune & 44.9 \dup{0.2} & 1806.1 \tokf{50.0} & 419.1 & 248.5 & 170.7 & 32.5 \\
    N\"uwa & \textbf{45.1} \dup{0.4} & \underline{1734.2} \tokf{48.0} & \underline{373.2} & \textbf{209.8} & 163.4 & \underline{34.5} \\
    Ours (w/o MGLP) & 44.7 \dz & \textbf{1083.3} \tokf{30.0} & 395.0 & 274.5 & \textbf{120.6} & \textbf{47.2} \\
    Ours (w/ MGLP) & \underline{45.0} \dup{0.3} & \textbf{1083.3} \tokf{30.0} & \textbf{340.6} & \underline{219.6} & \underline{121.1} & \textbf{47.2} \\
    \bottomrule
  \end{tabular*}}%
\end{subtable}\hfill%
\begin{subtable}[t]{0.482\linewidth}
  \centering
  \caption{InternVL3-8B}
  \label{tab:appendix_internvl}
  \resizebox{\linewidth}{!}{%
  \begin{tabular*}{33.5em}{@{\extracolsep{\fill}}lcccccc@{}}
    \toprule
    Method & Acc.$\uparrow$ & Tokens$\downarrow$ & E2E$\downarrow$ & Prefill$\downarrow$ & Decode$\downarrow$ & Thru.$\uparrow$ \\
    \midrule
    \multicolumn{7}{@{}l}{\textbf{General VQA}} \\
    \midrule\addlinespace[1pt]
    \rowcolor{gray!10}[0pt][0pt] \multicolumn{7}{@{}l}{MME {\color{gray}(perception + cognition)}} \\
    IVC-Prune & 2385.75 \ddn{21.03} & \underline{1136.1} \tokf{49.1} & 152.82 & \underline{92.04} & 60.78 & 43.20 \\
    N\"uwa & 2288.94 \ddn{117.84} & 1171.7 \tokf{50.7} & \underline{133.50} & \textbf{82.81} & 50.70 & 52.07 \\
    Ours (w/o MGLP) & \textbf{2406.78} \dz & \textbf{337.3} \tokf{14.6} & 136.46 & 102.94 & \textbf{33.52} & \textbf{80.84} \\
    Ours (w/ MGLP) & \underline{2396.98} \ddn{9.80} & \textbf{337.3} \tokf{14.6} & \textbf{127.80} & 94.07 & \underline{33.73} & \underline{80.63} \\
    \midrule\addlinespace[1pt]
    \rowcolor{gray!10}[0pt][0pt] \multicolumn{7}{@{}l}{MMStar} \\
    IVC-Prune & 67.07 \ddn{1.53} & \underline{981.2} \tokf{49.0} & 113.02 & \underline{89.16} & 23.86 & 41.92 \\
    N\"uwa & 64.73 \ddn{3.87} & 1013.5 \tokf{50.6} & \textbf{100.55} & \textbf{80.97} & 19.58 & 51.07 \\
    Ours (w/o MGLP) & \textbf{68.60} \dz & \textbf{292.7} \tokf{14.6} & 108.06 & 95.46 & \textbf{12.60} & \textbf{79.39} \\
    Ours (w/ MGLP) & \underline{67.40} \ddn{1.20} & \textbf{292.7} \tokf{14.6} & \underline{102.25} & 89.63 & \underline{12.62} & \underline{79.25} \\
    \midrule\addlinespace[1pt]
    \rowcolor{gray!10}[0pt][0pt] \multicolumn{7}{@{}l}{GQA} \\
    IVC-Prune & \underline{62.43} \ddn{0.19} & \underline{1217.8} \tokf{48.9} & 127.58 & \underline{95.32} & 32.26 & 41.95 \\
    N\"uwa & 61.21 \ddn{1.41} & 1261.0 \tokf{50.7} & \textbf{111.19} & \textbf{85.10} & 26.09 & 51.54 \\
    Ours (w/o MGLP) & \textbf{62.55} \ddn{0.07} & \textbf{362.5} \tokf{14.6} & 125.29 & 108.48 & \underline{16.81} & \textbf{79.56} \\
    Ours (w/ MGLP) & 59.08 \ddn{3.54} & \textbf{362.5} \tokf{14.6} & \underline{114.67} & 98.35 & \textbf{16.33} & \underline{79.52} \\
    \midrule\addlinespace[1pt]
    \rowcolor{gray!10}[0pt][0pt] \multicolumn{7}{@{}l}{POPE {\color{gray}(mean F1 over random / popular / adversarial)}} \\
    IVC-Prune & 90.77 \ddn{0.30} & \underline{1212.8} \tokf{48.9} & 119.57 & \underline{95.40} & 24.17 & 41.38 \\
    N\"uwa & 90.21 \ddn{0.85} & 1256.8 \tokf{50.7} & \textbf{104.48} & \textbf{84.89} & 19.59 & 51.05 \\
    Ours (w/o MGLP) & \textbf{91.07} \dz & \textbf{361.3} \tokf{14.6} & 120.70 & 108.04 & \textbf{12.65} & \textbf{79.03} \\
    Ours (w/ MGLP) & \underline{90.99} \ddn{0.07} & \textbf{361.3} \tokf{14.6} & \underline{110.73} & 98.07 & \underline{12.66} & \underline{78.97} \\
    \midrule
    \multicolumn{7}{@{}l}{\textbf{Spatial reasoning}} \\
    \midrule\addlinespace[1pt]
    \rowcolor{gray!10}[0pt][0pt] \multicolumn{7}{@{}l}{CLEVR-Spatial} \\
    IVC-Prune & \underline{99.5} \ddn{0.1} & \underline{896.0} \tokf{50.0} & 90.7 & \underline{70.8} & 19.9 & 50.3 \\
    N\"uwa & 99.3 \ddn{0.3} & 907.6 \tokf{50.6} & \textbf{84.7} & \textbf{65.2} & \underline{19.5} & 51.3 \\
    Ours (w/o MGLP) & \textbf{99.6} \dz & \textbf{262.9} \tokf{14.7} & 92.4 & 79.8 & \textbf{12.6} & \textbf{79.5} \\
    Ours (w/ MGLP) & \textbf{99.6} \dz & \textbf{262.9} \tokf{14.7} & \underline{86.0} & 73.4 & \textbf{12.6} & \underline{79.3} \\
    \midrule\addlinespace[1pt]
    \rowcolor{gray!10}[0pt][0pt] \multicolumn{7}{@{}l}{What's Up} \\
    IVC-Prune & 73.2 \dup{0.1} & \underline{1265.4} \tokf{48.7} & 157.8 & 104.1 & 53.7 & 48.2 \\
    N\"uwa & 72.9 \ddn{0.2} & 1316.3 \tokf{50.7} & 148.2 & \textbf{96.5} & 51.8 & 49.6 \\
    Ours (w/o MGLP) & \textbf{73.9} \dup{0.7} & \textbf{378.1} \tokf{14.5} & \underline{144.1} & 113.4 & \textbf{30.7} & \textbf{80.7} \\
    Ours (w/ MGLP) & \underline{73.7} \dup{0.5} & \textbf{378.1} \tokf{14.5} & \textbf{133.2} & \underline{102.3} & \underline{30.8} & \underline{80.4} \\
    \midrule\addlinespace[1pt]
    \rowcolor{gray!10}[0pt][0pt] \multicolumn{7}{@{}l}{SpinBench} \\
    IVC-Prune & 65.5 \ddn{1.1} & \underline{1642.1} \tokf{49.2} & 180.0 & \underline{132.7} & \underline{47.3} & 50.8 \\
    N\"uwa & 65.9 \ddn{0.8} & 1690.7 \tokf{50.7} & \textbf{167.9} & \textbf{120.1} & 47.8 & 52.2 \\
    Ours (w/o MGLP) & \underline{66.8} \dup{0.2} & \textbf{483.7} \tokf{14.5} & 188.0 & 157.3 & \textbf{30.7} & \textbf{80.5} \\
    Ours (w/ MGLP) & \textbf{66.9} \dup{0.2} & \textbf{483.7} \tokf{14.5} & \underline{171.2} & 140.5 & \textbf{30.7} & \underline{79.9} \\
    \midrule\addlinespace[1pt]
    \rowcolor{gray!10}[0pt][0pt] \multicolumn{7}{@{}l}{3DSRBench} \\
    IVC-Prune & 52.20 \ddn{0.30} & \underline{1224.7} \tokf{48.8} & 121.91 & \underline{97.74} & 24.17 & 41.38 \\
    N\"uwa & 52.20 \ddn{0.30} & 1270.3 \tokf{50.7} & \textbf{106.80} & \textbf{87.27} & 19.53 & 51.19 \\
    Ours (w/o MGLP) & \textbf{52.50} \dz & \textbf{365.1} \tokf{14.6} & 122.93 & 110.26 & \textbf{12.67} & \textbf{78.91} \\
    Ours (w/ MGLP) & \underline{52.30} \ddn{0.20} & \textbf{365.1} \tokf{14.6} & \underline{112.65} & 99.94 & \underline{12.71} & \underline{78.67} \\
    \midrule\addlinespace[1pt]
    \rowcolor{gray!10}[0pt][0pt] \multicolumn{7}{@{}l}{SpatialScore} \\
    IVC-Prune & 40.70 \ddn{0.31} & \underline{2782.5} \tokf{49.2} & 310.40 & \underline{217.56} & 92.83 & 46.44 \\
    N\"uwa & \underline{40.72} \ddn{0.29} & 2867.5 \tokf{50.7} & \textbf{265.34} & \textbf{184.62} & 80.72 & 52.29 \\
    Ours (w/o MGLP) & \textbf{40.77} \ddn{0.23} & \textbf{815.5} \tokf{14.4} & 313.17 & 256.45 & \textbf{56.71} & \textbf{80.91} \\
    Ours (w/ MGLP) & 40.43 \ddn{0.58} & \textbf{815.5} \tokf{14.4} & \underline{284.53} & 225.87 & \underline{58.66} & \underline{80.41} \\
    \bottomrule
  \end{tabular*}}%
\end{subtable}
\end{table*}

\section{Additional Results of Sec.~\ref{sec:efficientspatialreasoning}: Spatial Heads for Efficient Spatial Reasoning}

\subsection{Detailed Results on Qwen3-VL-8B}
Tab.~\ref{tab:appendix_qwen} reports the per-benchmark results underlying Fig.~\ref{fig:per_benchmark_acc}.
All experiments in this section use Qwen3-VL-8B and cover four general VQA benchmarks and five spatial reasoning benchmarks.

\paragraph{Benchmarks.}
For general VQA, we use MME~\citep{fu2026mme} (2,374 questions), for which we report the total of the perception and cognition scores; MMStar~\citep{chen2024are} (1,500 questions); the balanced test-dev split of GQA~\citep{hudson2019gqa} (12,578 questions); and POPE~\citep{li-etal-2023-evaluating} (9,000 questions), for which we report the mean F1 over the random, popular, and adversarial splits (3,000 questions each).
For spatial reasoning, we use CLEVR-Spatial (2,286 questions), What's Up~\citep{kamath2023s} (4,958), SpinBench~\citep{zhang2026spinbench} (2,599), 3DSRBench~\citep{Ma_2025_ICCV}, and SpatialScore~\citep{wu2026spatialscore} (5,025).
3DSRBench is scored with its circular and flip protocol over 5,157 question groups, where a group counts as correct only if all of its variants are answered correctly; SpatialScore is scored with its official overall accuracy.

\paragraph{Setup.}
Our method retains 29.7--30.0\% of the visual KV cache on all benchmarks.
IVC-Prune and N\"uwa retain 47.9--50.0\%.
Latencies are averaged over all samples of each benchmark and measured under the same setting as Tab.~\ref{tab:kv_main}.

\paragraph{Accuracy.}
Despite retaining far fewer visual tokens than the baselines, Ours (w/o MGLP) never falls below Full KV: its accuracy changes by 0.0 to $+0.1$ points across all nine benchmarks.
Adding MGLP changes accuracy only marginally, with the largest drop being 0.5 points on GQA.

\paragraph{Efficiency.}
Ours (w/ MGLP) achieves the lowest end-to-end latency on all nine benchmarks.
The smaller cache consistently accelerates decoding: decode latency is lower than both of the two baselines, and throughput rises.
MGLP mainly reduces prefill latency on the benchmarks.

\end{document}